\documentclass[10pt,twocolumn,letterpaper]{article}
\usepackage[final]{iccv2027}
\usepackage{placeins}
\renewcommand{\ours}{NestGS}
\newcommand{\best}[1]{\textcolor{red}{#1}}
\newcommand{\runnerup}[1]{\textcolor{blue}{#1}}
\newcommand{\subhead}[1]{\par\vspace{4pt}\noindent\textbf{#1}\;}
\AtBeginDocument{%
  \setlength{\abovedisplayskip}{6pt plus 1.5pt minus 1.5pt}%
  \setlength{\belowdisplayskip}{6pt plus 1.5pt minus 1.5pt}%
  \setlength{\abovedisplayshortskip}{3.5pt plus 1pt minus 1pt}%
  \setlength{\belowdisplayshortskip}{5pt plus 1pt minus 1pt}%
  \setlength{\jot}{3.5pt}%
}

\title{\ours{}: Explicit Multi-LoD 2D Gaussian Decoding\\
for Image Reconstruction and Generation}

\author{
Pang Ko \qquad Renzhang Chen$^{\dagger}$ \qquad Cong Lin$^{\dagger}$ \qquad Xiaoxiang Liu$^{\dagger,\ddagger}$\\[2pt]
{\normalsize Jinan University}\\[1pt]
{\tt\scriptsize kopang@stu2025.jnu.edu.cn,\; \{jnulion, conglin, tlxx\}@jnu.edu.cn}
}

\begin{document}

\twocolumn[{%
  \renewcommand\twocolumn[1][]{#1}%
  \maketitle
  \vspace{-18pt}
  \begin{center}
    \makebox[0.87\textwidth]{%
      \makebox[0.143\textwidth][c]{\footnotesize\textbf{Full $K{=}16{,}384$}}\hfill
      \makebox[0.143\textwidth][c]{\footnotesize\textbf{$2{\times}$ zoom}}\hfill
      \makebox[0.143\textwidth][c]{\footnotesize\textbf{Adaptive $K{=}8{,}192$}}\hfill
      \makebox[0.143\textwidth][c]{\footnotesize\textbf{Tree $K{=}4{,}096$}}\hfill
      \makebox[0.143\textwidth][c]{\footnotesize\textbf{Tree $K{=}1{,}024$}}\hfill
      \makebox[0.143\textwidth][c]{\footnotesize\textbf{Ellipses (adapt.\ 1k)}}%
    }\\[1.5pt]
    \includegraphics[width=0.87\textwidth]{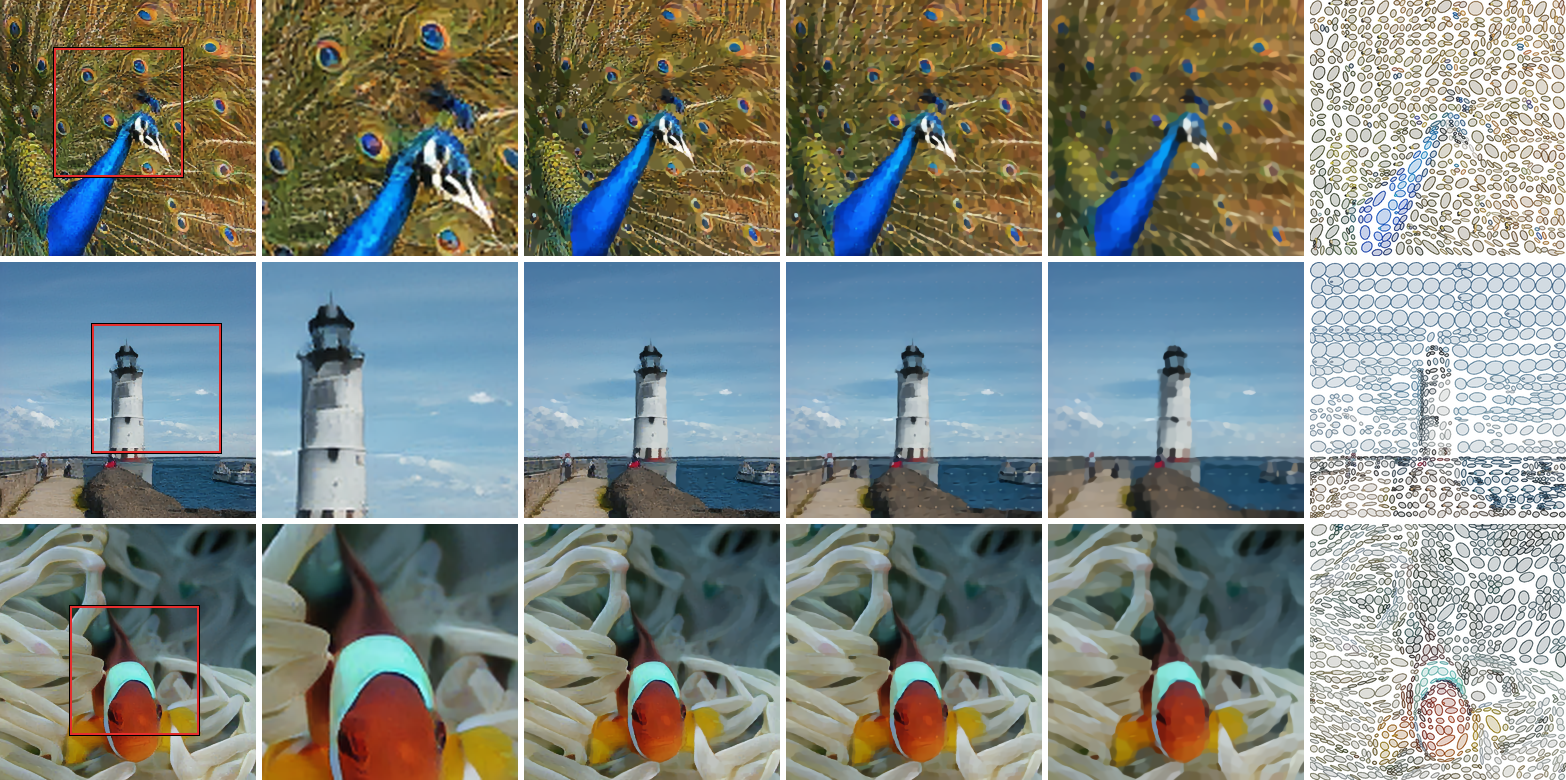}
    \vspace{-5pt}
    \captionof{figure}{\textbf{One latent, one decode, every level of detail.} \ours{} decodes a LightningDiT-XL latent into $16{,}384$ explicit RGB 2D Gaussians in $0.73\,\mathrm{ms}$ per image with no pixel decoder; every column comes from this single decode.}
    \label{fig:teaser}
  \end{center}
  \vspace{2pt}
}]
{\renewcommand{\thefootnote}{}\footnotetext{$^{\dagger}$Co-corresponding authors who contributed equally to this work.\; $^{\ddagger}$Project leader.}}

\begin{abstract}
Current latent image generators end in a pixel decoder that outputs every sample as a single fixed raster grid.
We ask whether this decoder can instead yield an explicit, editable representation while keeping the standard latent interface intact.
We present \textbf{\ours{}}, which innovatively redesigns the decoding process as a drop-in replacement for the pixel decoder: a lightweight network maps a latent to the parameters of RGB 2D Gaussians, and an analytic rasterizer renders them as a nested multi-level-of-detail (LoD) hierarchy.
Decoding straight to explicit primitives is not trivial: adversarial training opens black pinholes, dropping primitives tears holes at coarse budgets, and coarse and fine levels compete during training.
\ours{} answers these failures with three corresponding designs: (1)~coverage-safe normalized splatting, (2)~a closed-form nested Gaussian merge tree, and (3)~coarse-to-fine progressive supervision.
We test \ours{} rigorously against state-of-the-art methods.
In both reconstruction and generation, \ours{} performs comparably, reaching $27.27\,$dB PSNR and $1.73$ FID-50K, while it significantly lowers decoding cost and memory use.
As an advantageous by-product of its explicit nature, \ours{} gives downstream tasks more room for manipulation: every sample can be re-budgeted, refocused, and transformed without decoding again.
\end{abstract}

\begin{figure}[t]
  \centering
  \includegraphics[width=\columnwidth]{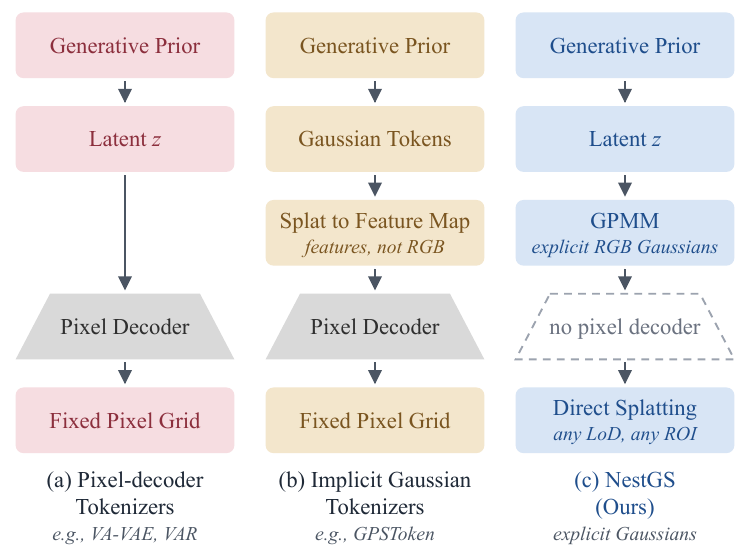}
  \vspace{-5pt}
  \caption{\textbf{Where Gaussians enter the decoder determines what the output can do.} (a)~and (b)~both end in a pixel decoder; (b)~splats Gaussian \emph{features}, not RGB, so explicit Gaussians need a second 2DGS fit. (c)~\ours{} decodes $z$ into \emph{explicit} RGB Gaussians that are splatted directly, and a merge tree gives every LoD. Decoder sizes: $41.4\mathrm{M}$ (VA-VAE), $33.09\mathrm{M}$ (GPSToken-L256), $10.14\mathrm{M}$ (GPMM).}
  \label{fig:paradigm}
\end{figure}

\section{Introduction}
\label{sec:intro}

Latent generative models split image synthesis between a compact tokenizer and a latent prior~\cite{rombach2022ldm,ma2024sit,tian2024var,yao2025vavae}.
Recent work has reshaped both the latent space and the prior, but the last step has mostly stayed the same: a heavy pixel decoder, a neural network that maps the latent to one fixed raster grid.
This design assumes that decoding ends with a finished image.
Many uses of a generated image do not end there.
An interactive tool may preview a sample at several budgets, refine only the region a user selects, or zoom and rotate it continuously.
A pixel pyramid cached after one decode can serve previews, but every level spends its resolution uniformly, and every zoom or rotation resamples pixels.
A merge tree of explicit RGB 2D Gaussians~\cite{zhang2024gaussianimage,zhang2025imagegs} can instead spend a fixed budget unevenly across the image and transform analytically, without storing raster copies or resampling pixels.
We therefore ask: \textcolor{iccvblue}{\emph{``Can a standard latent generator decode directly into such a tree, with no pixel decoder in between, and still stay close to pixel decoders in quality?''}}

In Fig.~\ref{fig:paradigm}, \textbf{pixel-decoder tokenizers} (SD-VAE~\cite{rombach2022ldm}, VA-VAE~\cite{yao2025vavae}) emit one fixed raster; \textbf{progressive priors} (VAR~\cite{tian2024var}, FlexTok~\cite{bachmann2025flextok}) couple hierarchy to generation order and prior, while \ours{} decouples it with a flat prior and closed-form $2{\times}2$ LoD tree.
\textbf{Continuous/coordinate decoders} (InfGen~\cite{han2025infgen}, LIIF-LDM~\cite{kim2024arbscale}) rerun a per-pixel neural pass per scale or view, emitting flat rasters.
\textbf{Implicit Gaussian tokenizers} (GaussianToken~\cite{gaussiantoken2025}, VGQ~\cite{vgq2025}, GPSToken~\cite{gpstoken2025}) splat high-dimensional features into a heavy pixel CNN, trading explicit editability for low rFID; RGB Gaussians then need post-hoc fitting, which adds cost and, on Imagenette, error.
\textbf{Feed-forward 2DGS}~\cite{zeng2025instantgi,zeng2026air,zhou2026gaussifier} needs an input image and has no sampleable latent.
None of these families both keeps a standard flat prior and outputs explicit RGB primitives that render without a neural network.

\begin{figure*}[t]
  \centering
  \includegraphics[width=0.96\textwidth]{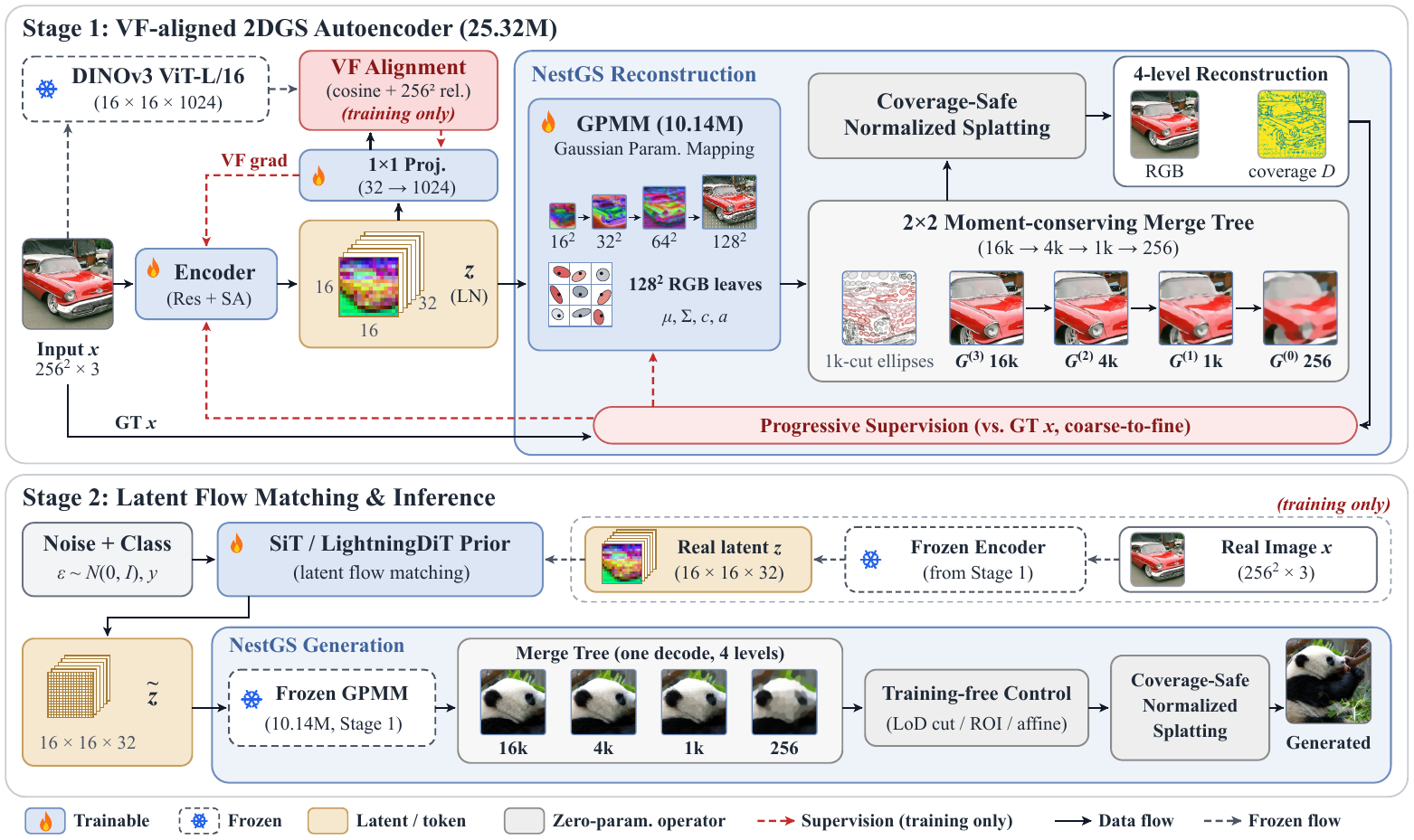}
  \vspace{-6pt}
  \caption{\textbf{\ours{} turns one latent into a full tree of explicit Gaussians.} Top: Stage~1 trains the explicit 2DGS autoencoder, or only the decoder on frozen pretrained latents; losses act on all four levels ($\mathcal{L}_{\text{rec}}, \mathcal{L}_{\text{cov}}, \mathcal{L}_{\text{LPIPS}}$) and on the leaves ($\mathcal{L}_{\text{DINO}}, \mathcal{L}_{\text{GAN}}$). GPMM thumbnails are real decoder activations for this image (PCA views at $16^2$--$64^2$, leaf colours at $128^2$). Bottom: Stage~2 trains a standard latent prior; at inference, one decode yields the full tree for LoD, ROI, and affine control.}
  \label{fig:pipeline}
\end{figure*}

We find that the direct route fails in three ways, and each failure exposes one requirement of an explicit decoder (Sec.~\ref{sec:method_motivate}).
First, perceptual and adversarial losses shrink the Gaussians to sharpen texture, and clamped splatting then turns the low-coverage gaps between them into black pinholes; splatting must therefore stay unbiased when coverage drops.
Second, dropping primitives from a flat set to meet a smaller budget tears holes; coarser budgets must therefore come from merging, not deleting.
Third, supervising only the leaves lets merged levels collapse into block mosaics, while fixed heavy coarse weights hold back leaf detail; the levels must therefore share training through a schedule.

\ours{} meets these requirements with three components (Sec.~\ref{sec:method}): coverage-safe normalized splatting with bounded geometry and a soft coverage floor; a zero-parameter nested $2{\times}2$ merge tree ($16\mathrm{k}{\to}4\mathrm{k}{\to}1\mathrm{k}{\to}256$) that conserves mass and spread; and coarse-to-fine progressive supervision.
Because the decoder reads the standard $16{\times}16{\times}32$ latent, an off-the-shelf prior samples $z$ as usual.
The decoder trains end to end with its own encoder or alone on frozen pretrained latents, and in both cases the output supports LoD, ROI, and affine control without further training (Fig.~\ref{fig:teaser}).

Our contributions are:
\begin{itemize}\setlength{\itemsep}{1pt}\setlength{\topsep}{2.5pt}\setlength{\parsep}{0pt}\setlength{\leftmargin}{12pt}
  \item We propose an \textbf{explicit 2D Gaussian latent decoding pipeline}. To the best of our knowledge, this is the first explicit 2D Gaussian decoder that drops into a standard latent generator for natural images.
  \item \textbf{A failure analysis and a stable recipe for explicit decoding.} Coverage-safe normalized splatting with bounded geometry and a soft coverage floor suppresses adversarial pinholes; a closed-form nested merge tree~\cite{runnalls2007gmr} derives four LoDs with zero extra parameters and moves budget to an ROI after decoding without tearing holes; progressive supervision rebalances the coarse--fine trade-off.
  \item \textbf{Extensive experiments show that explicit decoding is efficient, close to pixel decoders in fidelity, and controllable.} On ImageNet-1K, AFHQ-256, and Imagenette-256, \ours{} decodes $5.64\times$ faster with $4.61\times$ less memory than VA-VAE's pixel decoder, stays close to them in reconstruction and generation under matched encoders and priors, works both end to end and as a drop-in decoder for pretrained priors such as LightningDiT-XL, and re-budgets, refocuses, and transforms every sample in milliseconds without retraining.
\end{itemize}

\section{Related Work}
\label{sec:related}

\noindent\textbf{2D Gaussian splatting for images.}
Early 2D Gaussian splatting (2DGS) methods optimize Gaussians for each image~\cite{zhang2024gaussianimage,zhang2025imagegs,lig2025,pgsvc2026,cpgs2026}; they compress well and render in real time, but fitting each image is slow.
Feed-forward predictors, including Instant-GI~\cite{zeng2025instantgi}, Fast-2DGS~\cite{wang2026fast2dgs}, AIR~\cite{zeng2026air}, and Gaussifier~\cite{zhou2026gaussifier}, amortize this fitting into one network pass, and Gaussian super-resolution methods~\cite{chen2025gsasr,peng2026continuoussr,mo2026flowgs} apply the same idea to upsampling.
All of them represent a given input image, and none offers a sampleable latent space for generating new ones.
In 3D, ARGS~\cite{ruan2026args} predicts hierarchical 3DGS trees autoregressively with a dedicated tree network, GaussianDiT~\cite{yang2026gaussiandit} decodes latents into 3D Gaussians, and other generators emit vector paths~\cite{lopes2019svgvae,reddy2021im2vec} or strokes~\cite{zheng2026pictura}.
\ours{} instead pairs a standard, non-hierarchical latent prior with a single-pass explicit decoder, and its hierarchy follows in closed form with no extra parameters.

\noindent\textbf{Image tokenizers.}
Latent generators compress pixels via a tokenizer; Table~\ref{tab:in1k_stage1} compares the main families.
Discrete and 1D tokenizers such as VAR-VAE~\cite{tian2024var}, TiTok~\cite{yu2024titok}, SoftVQ-VAE~\cite{chen2025softvq}, FlexTok~\cite{bachmann2025flextok}, and LoT Diffusion~\cite{lotdiffusion2026} explore multi-scale quantization, compact 1D prefixes, or variable token density, and they decode through pixel-space CNN, ViT, or flow-matching decoders.
Implicit Gaussian tokenizers, namely GaussianToken~\cite{gaussiantoken2025}, VGQ~\cite{vgq2025}, and GPSToken~\cite{gpstoken2025}, parameterize tokens with 2D Gaussians, but they splat abstract \emph{features} that a heavy pixel decoder, such as the SDXL decoder, turns into an image.
Foundation-aligned continuous tokenizers, including VA-VAE~\cite{yao2025vavae}, REPA-E~\cite{leng2025repae}, SVG~\cite{shi2025svg}, and AlignTok~\cite{chen2026aligntok}, align the latent space with vision foundation models to speed up diffusion training, and they keep pixel decoders.
InfGen~\cite{han2025infgen} swaps the VAE decoder of a frozen latent generator for one that decodes to any resolution, and implicit-decoder generators~\cite{kim2024arbscale,park2024ddmi} reach any scale through a coordinate network; both still emit one raster per size.
\ours{} keeps the tokenizer and its compact continuous latent, and replaces only the pixel decoder with a Gaussian parameter mapping module and an analytic multi-LoD rasterizer.

\section{\ours{}: Explicit Multi-LoD 2DGS without Pixel Decoders}
\label{sec:method}

\textbf{Overview.}
In Fig.~\ref{fig:pipeline}, Stage~1 (top, reconstruction) encodes the image to $z$, decodes $z$ to explicit RGB leaf Gaussians, merges them into four nested LoDs, and rasterizes every level; Stage~2 (bottom, generation) samples $z$ from a standard prior for the frozen decoder.
Of the three designs, the moment-conserving merge tree follows the GPMM and coverage-safe normalized splatting is the rasterizer (Sec.~\ref{sec:method_design}); progressive supervision is the red loop over all four levels (Sec.~\ref{sec:method_arch}).

\subsection{Failure Modes of Explicit 2DGS Decoding}
\label{sec:method_motivate}

\begin{figure*}[t!]
  \centering
  \makebox[0.96\textwidth]{%
    \makebox[0.309\textwidth][c]{\small\textbf{(a) Coverage safeguards}}\hfill
    \makebox[0.309\textwidth][c]{\small\textbf{(b) Moment-conserving merge tree}}\hfill
    \makebox[0.309\textwidth][c]{\small\textbf{(c) Progressive supervision}}%
  }\\[2.5pt]
  \makebox[0.96\textwidth]{%
    \makebox[0.1525\textwidth][c]{\footnotesize Clamped + GAN}\hspace{0.0035\textwidth}%
    \makebox[0.1525\textwidth][c]{\footnotesize Safeguards (Ours)}\hfill
    \makebox[0.1525\textwidth][c]{\footnotesize Non-tree drop ($2\mathrm{k}$)}\hspace{0.0035\textwidth}%
    \makebox[0.1525\textwidth][c]{\footnotesize Merge tree ($2\mathrm{k}$, Ours)}\hfill
    \makebox[0.1525\textwidth][c]{\footnotesize Leaf-only ($1\mathrm{k}$)}\hspace{0.0035\textwidth}%
    \makebox[0.1525\textwidth][c]{\footnotesize Progressive ($1\mathrm{k}$, Ours)}%
  }\\[2pt]
  \includegraphics[width=0.96\textwidth]{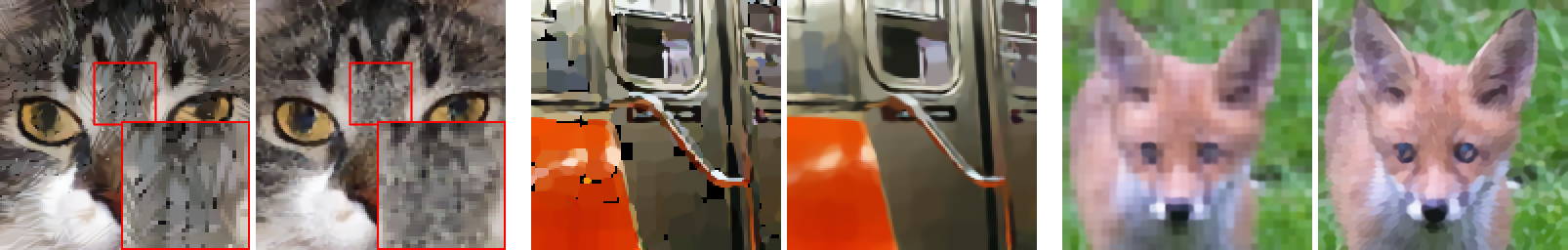}
  \vspace{-5pt}
  \caption{\textbf{Explicit 2DGS decoding fails in three ways, and each has a direct fix.} (a)~GAN training with clamped splatting leaves black pinholes where $D{<}1$; coverage-safe normalized splatting removes them (insets: $2{\times}$ zoom of the red box). (b)~At $K{=}2\mathrm{k}$, dropping leaves tears holes; the merge tree does not. (c)~At $K{=}1\mathrm{k}$, leaf-only supervision gives block mosaics; progressive supervision does not.}
  \label{fig:three_failures}
  \vspace{-3pt}
\end{figure*}

When we train a 2DGS autoencoder without a pixel decoder under perceptual and adversarial supervision, three failures appear (Fig.~\ref{fig:three_failures}).

\subhead{Adversarial Pinholes.}
Clamping the denominator at one, $\max(D,1)$, composites partial coverage over black, like alpha blending onto a black background~\cite{kerbl20233dgs}. Under blurry MSE training this is harmless, because the local density $D$ stays well above $1$. Perceptual and adversarial losses, however, shrink the Gaussians to sharpen texture. Wherever $D$ falls below $1$, the pixel darkens and visible pinholes appear.

\subhead{Pruning Holes.}
Removing primitives from a flat leaf set leaves gaps that no remaining primitive covers. At coarse budgets, these gaps turn into black holes (Fig.~\ref{fig:three_failures}b).

\subhead{Cross-Level Competition.}
A leaf-only model reconstructs sharp $16\mathrm{k}$ images, but its merged levels collapse into block mosaics. Heavy fixed weights on the coarse levels keep the tree coherent, but they hold back leaf detail.

\subsection{Coverage-Safe Decoding and Merge Tree}
\label{sec:method_design}
\label{sec:method_pinhole}

Each failure maps to one component: coverage safeguards and a merge tree (this section), plus progressive supervision (Sec.~\ref{sec:method_arch}); Alg.~\ref{alg:nestgs} summarizes decoding and cutting.

\begin{figure}[t]
  \centering
  {\scriptsize\makebox[0.25\columnwidth][c]{16k render}\makebox[0.25\columnwidth][c]{Latent PCA}\makebox[0.25\columnwidth][c]{Coverage $D$}\makebox[0.25\columnwidth][c]{Ellipses, 1k}}\\[1pt]
  \includegraphics[width=\columnwidth]{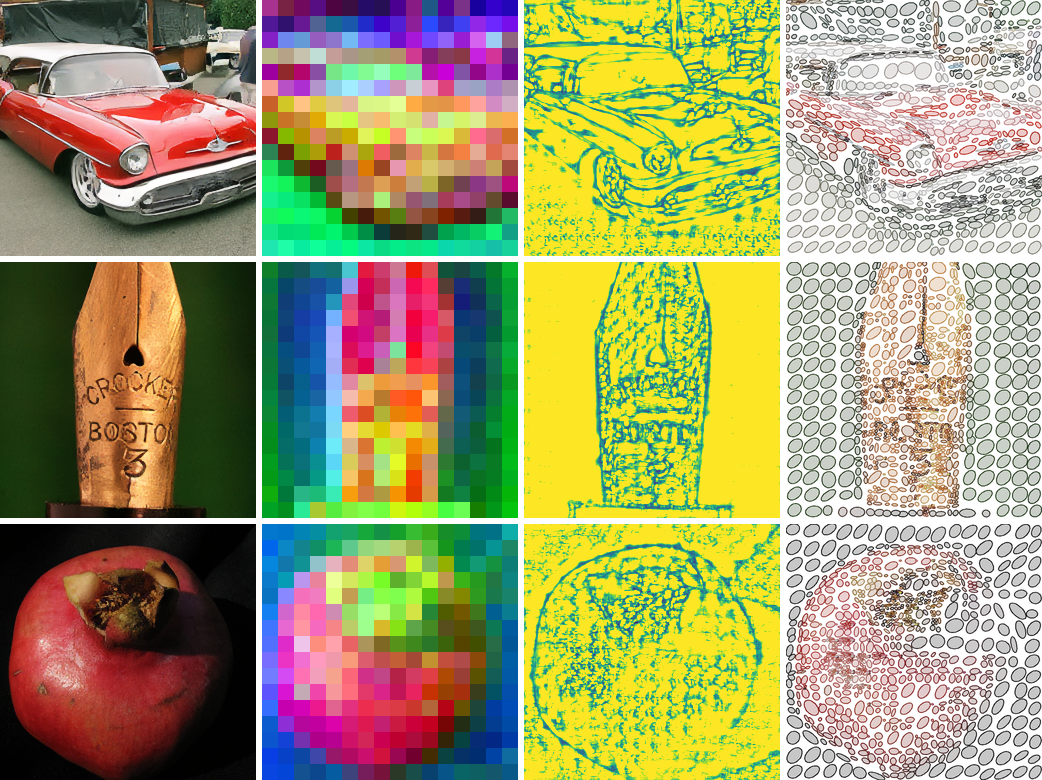}
  \vspace{-14pt}
  \caption{\textbf{The decoder output is a readable set of primitives.} Left to right: the $16\mathrm{k}$ render, the top-3 principal components of $z$, coverage $D(\mathbf{p})$, above $1$ at over $99\%$ of pixels (yellow: ${\geq}50$), and the $1\mathrm{k}$ Gaussians of an adaptive cut.}
  \label{fig:method_internals}
\end{figure}

\subhead{Coverage-Safe Explicit Decoding.}
A lightweight Gaussian parameter mapping module (GPMM) $D_{\text{dec}}$, a convolutional network, maps the latent $z$ directly to a $128{\times}128$ grid of leaf RGB 2D Gaussians, each parameterized by center $\boldsymbol{\mu}_i$, covariance $\boldsymbol{\Sigma}_i$, color $\mathbf{c}_i$, and amplitude $a_i$.
The network thus predicts only nine numbers per $2{\times}2$ pixel cell and never synthesizes texture at full resolution; a parameter-free rasterizer forms the image.
Three safeguards keep coverage healthy under adversarial training.
(i)~\emph{Coverage-normalized splatting} evaluates each primitive's 2D Gaussian kernel over its $3\sigma$ support and divides by the actual local coverage $D(\mathbf{p})$ in FP32 instead of clamping at $1$:
\begin{equation}
  \begin{aligned}
    \hat{I}(\mathbf{p}) &= \frac{\sum_i w_i(\mathbf{p})\,\mathbf{c}_i}{\max\!\big(D(\mathbf{p}),\,\varepsilon\big)}, \qquad D(\mathbf{p}) = \textstyle\sum_i w_i(\mathbf{p}), \\
    w_i(\mathbf{p}) &= a_i \exp\!\big({-}\tfrac{1}{2}(\mathbf{p}-\boldsymbol{\mu}_i)^\top \boldsymbol{\Sigma}_i^{-1}(\mathbf{p}-\boldsymbol{\mu}_i)\big),
  \end{aligned}
  \label{eq:unclamped_splat}
\end{equation}
with $\varepsilon = 10^{-4}$ guarding against division by zero, so a low-coverage gap keeps its color instead of fading to black.
(ii)~\emph{Bounded geometry} anchors each leaf to its grid cell with offsets of at most $\pm 3\,$px, a minimum scale of $0.55\,$px, and an aspect ratio of at most $4$, ruling out needle-thin slivers.
(iii)~A \emph{soft coverage floor} $\mathcal{L}_{\text{cov}}$ penalizes $D(\mathbf{p})<0.8$ at every level of the hierarchy (Sec.~\ref{sec:method_arch}).
Figure~\ref{fig:method_internals} shows the resulting coverage map and primitives.

\subhead{Nested Gaussian Merge Tree.}\label{sec:method_tree}
Following classical Gaussian mixture reduction~\cite{runnalls2007gmr,kerbl2024hierarchical}, we merge $2{\times}2$ sibling groups of the leaf grid $\mathcal{G}^{(3)}$ recursively into three coarser levels $\mathcal{G}^{(2)},\mathcal{G}^{(1)},\mathcal{G}^{(0)}$ with $4{,}096$, $1{,}024$, and $256$ primitives. Because the grid fixes sibling groups, the hierarchy requires no parameters or extra network passes. Weighting each child by its integral mass $m_j = 2\pi a_j\sqrt{\det\boldsymbol{\Sigma}_j}$, a $2{\times}2$ group merges into a parent $g_p$ of total mass $M_p=\sum_j m_j$:
\begin{equation}
  \begin{aligned}
    \boldsymbol{\mu}_p &= \tfrac{1}{M_p}\textstyle\sum_{j} m_j \boldsymbol{\mu}_j, \qquad
    \mathbf{c}_p = \tfrac{1}{M_p}\textstyle\sum_{j} m_j \mathbf{c}_j, \\
    \boldsymbol{\Sigma}_p &= \tfrac{1}{M_p}\textstyle\sum_{j} m_j\big(\boldsymbol{\Sigma}_j + (\boldsymbol{\mu}_j - \boldsymbol{\mu}_p)(\boldsymbol{\mu}_j - \boldsymbol{\mu}_p)^\top\big), \\
    a_p &= M_p\,\big/\,\big(2\pi\sqrt{\det\boldsymbol{\Sigma}_p}\big).
  \end{aligned}
  \label{eq:merge_cov}
\end{equation}
The parallel-axis spread term in Eq.~\eqref{eq:merge_cov} stretches each parent ellipse over its four children, keeping coarse levels free of holes while $a_p$ conserves total mass $M_p$.

\begin{table*}[t]
  \centering
  \footnotesize
  \renewcommand{\arraystretch}{0.96}
  \setlength{\aboverulesep}{2.2pt}\setlength{\belowrulesep}{2.2pt}
  \setlength{\tabcolsep}{5pt}
  \caption{\textbf{Without a pixel decoder, \ours{} ranks second in PSNR and decodes fastest among timed baselines.} ImageNet-1K val ($50\mathrm{k}$, $256^2$); ten public checkpoints from eight families, re-evaluated in one pipeline and grouped as in Fig.~\ref{fig:paradigm}. Best in red, second best in blue.}
  \label{tab:in1k_stage1}
  \begin{tabular}{lcccccc}
    \toprule
    \textbf{Method} & \textbf{Latent} & \textbf{Params} & \textbf{Dec.\ (ms)$\downarrow$} & \textbf{rFID$\downarrow$} & \textbf{PSNR$\uparrow$} & \textbf{LPIPS$\downarrow$} \\
    \midrule
    \multicolumn{7}{l}{\textit{1D / VQ tokenizers with pixel decoders (Fig.~\ref{fig:paradigm}a)}} \\
    FlexTok-d12~\cite{bachmann2025flextok} & $256{\times}16\text{b}$ & 341.7M & --- & 2.94 & 18.57 & 0.2345 \\
    TiTok-S-128~\cite{yu2024titok} & $128{\times}12\text{b}$ & 83.7M & 3.85 & 1.71 & 17.73 & 0.2162 \\
    VAR-VAE~\cite{tian2024var} & $680{\times}12\text{b}$ & 109.0M & 6.43 & 0.92 & 22.58 & 0.1044 \\
    SoftVQ-VAE (L-64)~\cite{chen2025softvq} & $64{\times}32$ & 608.1M & 2.71 & 0.61 & 22.98 & 0.0926 \\
    \midrule
    \multicolumn{7}{l}{\textit{Foundation-aligned continuous tokenizers with pixel CNN decoders (Fig.~\ref{fig:paradigm}a)}} \\
    VA-VAE (f16d32)~\cite{yao2025vavae} & $16{\times}16{\times}32$ & 69.8M & 4.91 & 0.29 & 26.32 & 0.0462 \\
    REPA-E (E2E-VA-VAE)~\cite{leng2025repae} & $16{\times}16{\times}32$ & 69.8M & 4.91$^\star$ & \runnerup{0.28} & 26.27 & 0.0479 \\
    SVG (DINOv3-S/16+)~\cite{shi2025svg} & $16{\times}16{\times}392$ & 83.0M & 4.94 & 0.72 & 22.50 & 0.1062 \\
    \midrule
    \multicolumn{7}{l}{\textit{Implicit Gaussian tokenizers: feature splatting + SDXL pixel decoder (Fig.~\ref{fig:paradigm}b)}} \\
    GPSToken-S64~\cite{gpstoken2025} & $64{\times}21$ & 127.5M & 11.70 & 1.33 & 22.39 & 0.1188 \\
    GPSToken-M128~\cite{gpstoken2025} & $128{\times}21$ & 127.8M & 11.72 & 0.66 & 24.40 & 0.0781 \\
    GPSToken-L256~\cite{gpstoken2025} & $256{\times}37$ & 128.7M & 11.87 & \best{0.23} & \best{29.60} & \runnerup{0.0401} \\
    \midrule
    \multicolumn{7}{l}{\textit{Matched pixel control and \ours{} (Fig.~\ref{fig:paradigm}c)}} \\
    Pixel CNN (same size as ours, VA-VAE enc.) & $16{\times}16{\times}32$ & 38.7M & 1.27 & 0.61 & 26.20 & 0.0503 \\
    \ours{} Drop-In (VA-VAE enc.) (Ours) & $16{\times}16{\times}32$ & 38.5M & \best{0.73} & 0.94 & 25.99 & 0.0563 \\
    \ours{} Base (Ours) & $16{\times}16{\times}32$ & 25.32M & \runnerup{0.87} & 1.17 & \runnerup{27.27} & \best{0.0342} \\
    \bottomrule
  \end{tabular}
  \vspace{2pt}
  \begin{minipage}{\textwidth}\scriptsize
  Dec.: decode + render; $^\star$VA-VAE decoder. LPIPS uses AlexNet, which our training loss also uses; under VGG LPIPS, VA-VAE leads ($0.1122$ vs.\ $0.1733$; App.~\ref{app:recon}, with SSIM).
  \end{minipage}
\end{table*}

\subsection{Training-Free Post-Decoding Control}
\label{sec:method_adaptive}

\begin{algorithm}[t]
  \caption{\ours{} decoding with an adaptive budget cut.}
  \label{alg:nestgs}
  \footnotesize
  \begin{algorithmic}[1]
    \REQUIRE latent $z$; budget $K$; optional ROI $\Omega$ and affine map $(\mathbf{A},\mathbf{b})$
    \ENSURE image $\hat{I}$
    \STATE $\mathcal{G}^{(3)} \leftarrow \mathrm{GPMM}(z)$ \hfill $\triangleright$ $16\mathrm{k}$ leaf Gaussians
    \FOR{$\ell = 2$ \textbf{down to} $0$}
      \STATE merge each $2{\times}2$ group of $\mathcal{G}^{(\ell+1)}$ into one parent \hfill $\triangleright$ Eq.~\eqref{eq:merge_cov}
    \ENDFOR
    \STATE $\mathcal{A} \leftarrow \mathcal{G}^{(0)}$ \hfill $\triangleright$ start from the $256$ roots
    \WHILE{$|\mathcal{A}| + 3 \le K$}
      \STATE pick the node $p\in\mathcal{A}$ with the largest $S_p$ \hfill $\triangleright$ Eq.~\eqref{eq:desc_priority}; $\times 100$ in $\Omega$
      \STATE replace $p$ in $\mathcal{A}$ with its four children
    \ENDWHILE
    \STATE \textbf{if} $(\mathbf{A},\mathbf{b})$ is given, map each Gaussian in $\mathcal{A}$ by Eq.~\eqref{eq:affine_equiv}
    \STATE \textbf{return} coverage-safe splatting of $\mathcal{A}$ \hfill $\triangleright$ Eq.~\eqref{eq:unclamped_splat}
  \end{algorithmic}
\end{algorithm}

\subhead{Adaptive LoD and ROI Cutting.}
Once decoded, the tree is cut, refocused, or transformed with no retraining or re-decoding (Fig.~\ref{fig:teaser}). For any intermediate budget $K{\in}[256, 16{,}384]$, adaptive cutting starts from $\mathcal{G}^{(0)}$ and splits nodes by a zero-parameter descendant-aware color-variance priority accumulated in the same $O(N)$ bottom-up merge pass:
\begin{equation}
  S_p = \sum_{j \in \text{Children}(p)}\!\big(S_j + m_j\|\mathbf{c}_j - \mathbf{c}_p\|_2^2\big), \qquad S_{\text{leaf}} = 0.
  \label{eq:desc_priority}
\end{equation}
This priority, cut in parallel on the GPU, keeps smooth backgrounds coarse and edges fine; scaling priorities inside a region $\Omega$ by $100$ concentrates budget on that ROI.

\subhead{Analytic Affine Transformations.}
Because 2D Gaussians are continuous functions of position, an affine map $(\mathbf{A},\mathbf{b})$ acts on their parameters directly, with no pixel resampling:
\begin{equation}
  \boldsymbol{\mu}_i' = \mathbf{A}\boldsymbol{\mu}_i + \mathbf{b}, \qquad
  \boldsymbol{\Sigma}_i' = \mathbf{A}\boldsymbol{\Sigma}_i\mathbf{A}^\top,
  \label{eq:affine_equiv}
\end{equation}
while color and amplitude stay unchanged; the transformed set rasterizes directly at any target resolution.

\subsection{Progressive Multi-LoD Training and Drop-In Use}
\label{sec:method_arch}

\subhead{Coarse-to-Fine Progressive Supervision.}
To rebalance the coarse--fine trade-off, we supervise the renders of all four levels. Leaf weights stay fixed, and late in training the coarse-level weights cosine-anneal to $9$--$20\%$ of their initial values:
\begin{equation}
  \begin{aligned}
    \mathcal{L}_{\text{AE}}(t) &= \textstyle\sum_{\ell=0}^{3} \big[\lambda_\ell(t)\mathcal{L}_{\text{rec}}^{(\ell)} + 0.15\,\mathcal{L}_{\text{cov}}^{(\ell)} + \beta_\ell(t)\mathcal{L}_{\text{LPIPS}}^{(\ell)}\big] \\
    &\quad + 0.20\,\mathcal{L}_{\text{DINO}}^{(3)} + 0.25\,\mathcal{L}_{\text{VF}} + w_{\text{gan}}(t)\,\mathcal{L}_{\text{GAN}}^{(3)},
  \end{aligned}
  \label{eq:ae_loss}
\end{equation}
where the per-level reconstruction and coverage losses are
\begin{equation}
  \begin{aligned}
    \mathcal{L}_{\text{rec}} &= \operatorname{mean}\!\sqrt{(\hat{I}{-}x)^2{+}10^{-6}} + 0.5\,\mathrm{MSE} \\
    &\quad + 0.25\,L_1(\nabla\hat{I},\nabla x), \\
    \mathcal{L}_{\text{cov}}(D) &= \tfrac{1}{HW}\textstyle\sum_{\mathbf{p}}\max\!\big(0,\,0.8 - D(\mathbf{p})\big)^2,
  \end{aligned}
  \label{eq:rec_cov_loss}
\end{equation}
with $\nabla$ denoting Sobel gradients. $\mathcal{L}_{\text{LPIPS}}$~\cite{zhang2018lpips} and $\mathcal{L}_{\text{GAN}}$~\cite{mescheder2018r1} sharpen fine texture; $\mathcal{L}_{\text{DINO}}$ distills frozen DINOv3~\cite{simeoni2025dinov3} semantics into the leaves; and $\mathcal{L}_{\text{VF}}$ aligns the latent space with DINOv3, following VA-VAE~\cite{yao2025vavae}. Appendix~\ref{app:protocol} gives the full schedules, feature-extractor details, and Stage-2 rectified-flow SiT~\cite{ma2024sit,liu2023rectified} settings.

\begin{figure*}[t]
  \centering
  \makebox[0.82\textwidth]{%
    \makebox[0.100\textwidth][c]{\fontsize{5.9}{7.0}\selectfont\textbf{GT}}\hfill
    \makebox[0.100\textwidth][c]{\fontsize{5.9}{7.0}\selectfont\textbf{SoftVQ-VAE}}\hfill
    \makebox[0.100\textwidth][c]{\fontsize{5.9}{7.0}\selectfont\textbf{VAR-VAE}}\hfill
    \makebox[0.100\textwidth][c]{\fontsize{5.9}{7.0}\selectfont\textbf{SVG}}\hfill
    \makebox[0.100\textwidth][c]{\fontsize{5.9}{7.0}\selectfont\textbf{VA-VAE}}\hfill
    \makebox[0.100\textwidth][c]{\fontsize{5.9}{7.0}\selectfont\textbf{GPSToken-L}}\hfill
    \makebox[0.100\textwidth][c]{\fontsize{5.9}{7.0}\selectfont\textbf{Adapt.\ 8k (Ours)}}\hfill
    \makebox[0.100\textwidth][c]{\fontsize{5.9}{7.0}\selectfont\textbf{\ours{} 16k (Ours)}}%
  }\\[1pt]
  \includegraphics[width=0.82\textwidth]{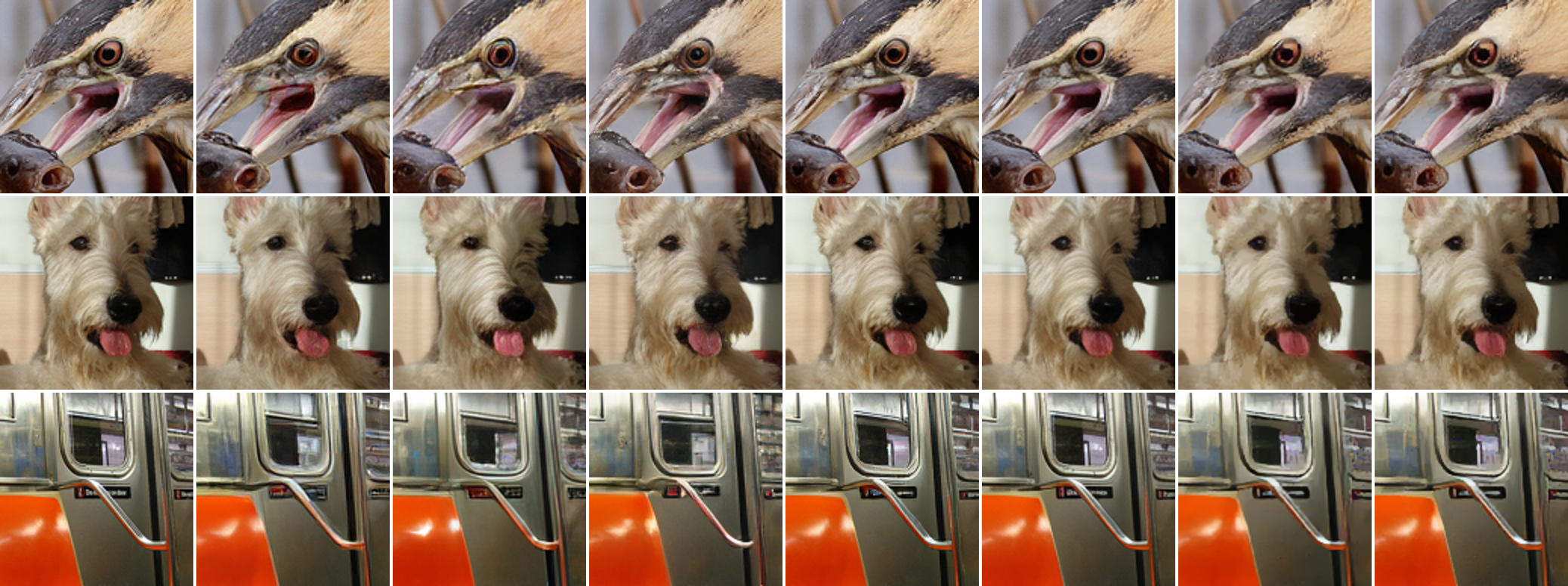}
  \vspace{-6pt}
  \caption{\textbf{Explicit Gaussians hold fine detail without a pixel decoder.} ImageNet-1K validation reconstructions, $2{\times}$ crops. Base \ours{} stays close to VA-VAE and GPSToken-L256 on plumage, fur, and chrome edges, and keeps finer eye and rail geometry than SVG, VAR-VAE, and SoftVQ-VAE even at an adaptive $8\mathrm{k}$ budget.}
  \label{fig:in1k_zoom}
\end{figure*}

\subhead{Drop-In Latent Adaptation.}
Since $D_{\text{dec}}$ reads only a standard $16{\times}16{\times}32$ latent, it also works as a \emph{drop-in decoder} for existing tokenizers. We freeze a pretrained encoder such as VA-VAE and train only $D_{\text{dec}}$ with Eq.~\eqref{eq:ae_loss}, without $\mathcal{L}_{\text{VF}}$. A pretrained prior such as LightningDiT-XL then yields multi-LoD 2DGS images without retraining. The prior, its sampler, and its guidance settings stay unchanged; only the decoder is trained.

\section{Experiments}
\label{sec:exp}

Our experiments answer four questions.
\textbf{Q1:} Can an explicit decoder reconstruct as well as pixel decoders, and at what cost (Sec.~\ref{sec:exp_stage1})?
\textbf{Q2:} Does generation quality hold when the decoder outputs Gaussians (Sec.~\ref{sec:exp_gen})?
\textbf{Q3:} What does the primitive tree enable after decoding (Sec.~\ref{sec:exp_control})?
\textbf{Q4:} Which component fixes which failure (Sec.~\ref{sec:exp_diag})?

\subsection{Experimental Setup}
\label{sec:exp_setup}

\subhead{Datasets and models.}
We follow ADM~\cite{dhariwal2021diffusion}, SiT~\cite{ma2024sit}, and LightningDiT~\cite{yao2025vavae} on $256{\times}256$ ImageNet-1K~\cite{deng2009imagenet} and re-evaluate every public baseline from its official checkpoint in one pipeline.
Base \ours{} is our full model with its own encoder; it trains for $200\mathrm{k}$ steps on two A800 GPUs, and an 80-epoch $130\mathrm{M}$ SiT-B/1 prior trains on one A800.
Static-weight \ours{} keeps the coarse-level weights fixed instead of annealing them (Sec.~\ref{sec:method_arch}).
To separate the encoder from explicit decoding, a $10.14\mathrm{M}$ drop-in \ours{} and a $10.27\mathrm{M}$ same-size pixel CNN train with one recipe on frozen VA-VAE latents, with matched SiT-B/1 priors.
Fixed-prior comparisons and ablations use AFHQ-256~\cite{choi2020starganv2} and Imagenette-256~\cite{howard2019imagenette} with a $43.1\mathrm{M}$ SiT prior.

\subhead{Metrics and timing.}
On all 50k validation images or 50k samples, we report rFID / ADM FID-50K~\cite{heusel2017fid}, PSNR, AlexNet LPIPS, and IS.
Because AlexNet LPIPS and DINOv3 appear in our losses, App.~\ref{app:recon} adds VGG LPIPS, held-out SSIM, and DINOv2 FD.
The \emph{pinhole rate} counts low-coverage pixels ($D(\mathbf{p}){<}1$) more than $0.25$ darker than the ground truth or, for samples, their $5{\times}5$ neighborhood.
Unless noted otherwise, latency and peak VRAM cover decoding and rasterization on one uncontended A800 at $B{=}32$.

\subsection{Reconstruction and Efficiency}
\label{sec:exp_stage1}

\subhead{Explicit decoding is faster and lighter than pixel decoding.}
Table~\ref{tab:in1k_stage1} and Fig.~\ref{fig:in1k_zoom} compare Base \ours{} with ten public checkpoints from eight tokenizer families.
With the same latent shape as VA-VAE, Base \ours{} reaches $27.27\,$dB PSNR and decodes $5.64\times$ faster with $4.61\times$ less memory (Table~\ref{tab:decoder_cost}).
The saving comes from a smaller decoder and from a trunk that stops at a $128^2$ Gaussian lattice instead of a $256^2$ raster; the rasterizer adds only $0.04\%$ of the decoder FLOPs.
Only GPSToken-L256, $5.08\times$ larger and $13.6\times$ slower to decode, leads in PSNR; the pixel decoders of VA-VAE and REPA-E still lead in rFID.

\subhead{Explicit decoding stays close to a pixel decoder of the same size.}
On frozen VA-VAE latents at matched decoder size, the explicit interface costs $0.21\,$dB PSNR and $0.33$ rFID and alone gives a $1.74\times$ speed-up (Table~\ref{tab:in1k_stage1}, bottom).
The remaining rFID gap to VA-VAE splits into similar parts from decoder size, the interface, and our encoder (App.~\ref{app:recon}).
The interface share likely reflects the primitive budget: one smooth Gaussian per $2{\times}2$ cell cannot place independent detail at every pixel.
Among feed-forward 2DGS predictors, \ours{} leads in rFID and LPIPS$_\text{A}$; Instant-GI and AIR lead in PSNR, and Gaussifier, which reads the ground truth at every refinement step, leads in all metrics (Table~\ref{tab:nongen_2dgs}).

\subsection{Generation through Explicit Gaussians}
\label{sec:exp_gen}

\begin{table*}[t]
  \centering
  \footnotesize
  \renewcommand{\arraystretch}{0.92}
  \setlength{\aboverulesep}{2.0pt}\setlength{\belowrulesep}{2.0pt}
  \setlength{\tabcolsep}{6pt}
  \caption{\textbf{Same latents, different decoders: ours reaches $1.73$ FID-50K on LightningDiT-XL latents and decodes fastest.} ImageNet-1K, $256^2$, 50k samples. Best per group in red (decode time and FID).}
  \label{tab:stage2_in1k}
  \begin{tabular}{llccc}
    \toprule
    \textbf{Model / Prior} & \textbf{Decoder} & \textbf{Dec.\ (ms)$\downarrow$} & \textbf{FID-50K$\downarrow$} & \textbf{IS$\uparrow$} \\
    \midrule
    \multicolumn{5}{l}{\textbf{Published results} (XL priors, $675\mathrm{M}$+; FID/IS from the papers, decode time measured by us)} \\
    DiT-XL/2~\cite{peebles2023dit} & Pixel CNN & --- & 2.27 & 278.2 \\
    SiT-XL/2~\cite{ma2024sit} & Pixel CNN & --- & 2.06 & 277.5 \\
    VAR-d30-re~\cite{tian2024var} & Pixel CNN & 6.43 & 1.73 & 350.2 \\
    GPSToken~\cite{gpstoken2025} & Implicit 2DGS + SDXL & 11.72 & 1.50 & --- \\
    REPA-E~\cite{leng2025repae} & Pixel CNN ($41.4\mathrm{M}$) & \best{4.91}$^\star$ & \best{1.12} & 302.9 \\
    \midrule
    \multicolumn{5}{l}{\textbf{Same LightningDiT-XL latents}: only the decoder changes} \\
    VA-VAE & Pixel CNN ($41.4\mathrm{M}$) & 4.91 & \best{1.28}$^\ddagger$ & 334.34 \\
    Pixel CNN (same size as ours) & Pixel CNN ($10.3\mathrm{M}$) & 1.27 & 1.43 & 324.12 \\
    \ours{} Drop-In $16\mathrm{k}$ (Ours) & Explicit 2DGS ($10.1\mathrm{M}$) & \best{0.73} & 1.73 & 313.64 \\
    \ours{} Drop-In adaptive $8\mathrm{k}$ (Ours) & Explicit 2DGS (tree cut) & 0.92$^\S$ & 3.40 & 286.29 \\
    \midrule
    \multicolumn{5}{l}{\textbf{Our single-GPU prior}: SiT-B/1 ($130\mathrm{M}$), 80 epochs} \\
    \multicolumn{5}{l}{\textit{Same VA-VAE latents: only the decoder changes}} \\
    VA-VAE & Pixel CNN ($41.4\mathrm{M}$) & 4.91 & \best{4.38} & 218.61 \\
    Pixel CNN (same size as ours) & Pixel CNN ($10.3\mathrm{M}$) & 1.27 & 4.47 & 215.35 \\
    \ours{} Drop-In $16\mathrm{k}$ (Ours) & Explicit 2DGS ($10.1\mathrm{M}$) & \best{0.73} & 5.03 & 206.53 \\
    \multicolumn{5}{l}{\textit{Own encoder, trained end to end}} \\
    \ours{} Base $16\mathrm{k}$ (Ours) & Explicit 2DGS ($10.1\mathrm{M}$) & 0.87 & 5.42 & 230.38 \\
    \ours{} Base adaptive $8\mathrm{k}$ (Ours) & Explicit 2DGS (tree cut) & 0.92$^\S$ & 6.99 & 213.84 \\
    \ours{} Base tree $4\mathrm{k}$ (Ours) & Explicit 2DGS (tree cut) & 0.85 & 14.94 & 156.9 \\
    \bottomrule
  \end{tabular}
  \vspace{2pt}
  \begin{minipage}{\textwidth}\scriptsize\centering
  Dec.: decode + render; ---: not reported (DiT/SiT decode with SD-VAE, which we did not time). $^\star$VA-VAE decoder; $^\S$same-pass GPU cut; $^\ddagger$paired latents. CFG and IS settings in App.~\ref{app:protocol}.
  \end{minipage}
  \vspace{-2pt}
\end{table*}

\begin{figure}[t]
  \centering
  \makebox[\linewidth]{%
    \makebox[0.1667\linewidth][c]{\fontsize{5.8}{6.8}\selectfont\textbf{VA-VAE (Pixel)}}%
    \makebox[0.8333\linewidth][c]{\scriptsize\textbf{\ours{} Drop-In (Ours) --- single decode}}%
  }\\[0.5pt]
  \makebox[\linewidth]{%
    \makebox[0.1667\linewidth][c]{\fontsize{5.8}{6.8}\selectfont 41.4M}%
    \makebox[0.1667\linewidth][c]{\scriptsize\textbf{16k}}%
    \makebox[0.1667\linewidth][c]{\scriptsize\textbf{Adapt.\ 8k}}%
    \makebox[0.1667\linewidth][c]{\scriptsize\textbf{Tree 4k}}%
    \makebox[0.1667\linewidth][c]{\scriptsize\textbf{Tree 1k}}%
    \makebox[0.1667\linewidth][c]{\scriptsize\textbf{Tree 256}}%
  }\\[1pt]
  \includegraphics[width=\linewidth]{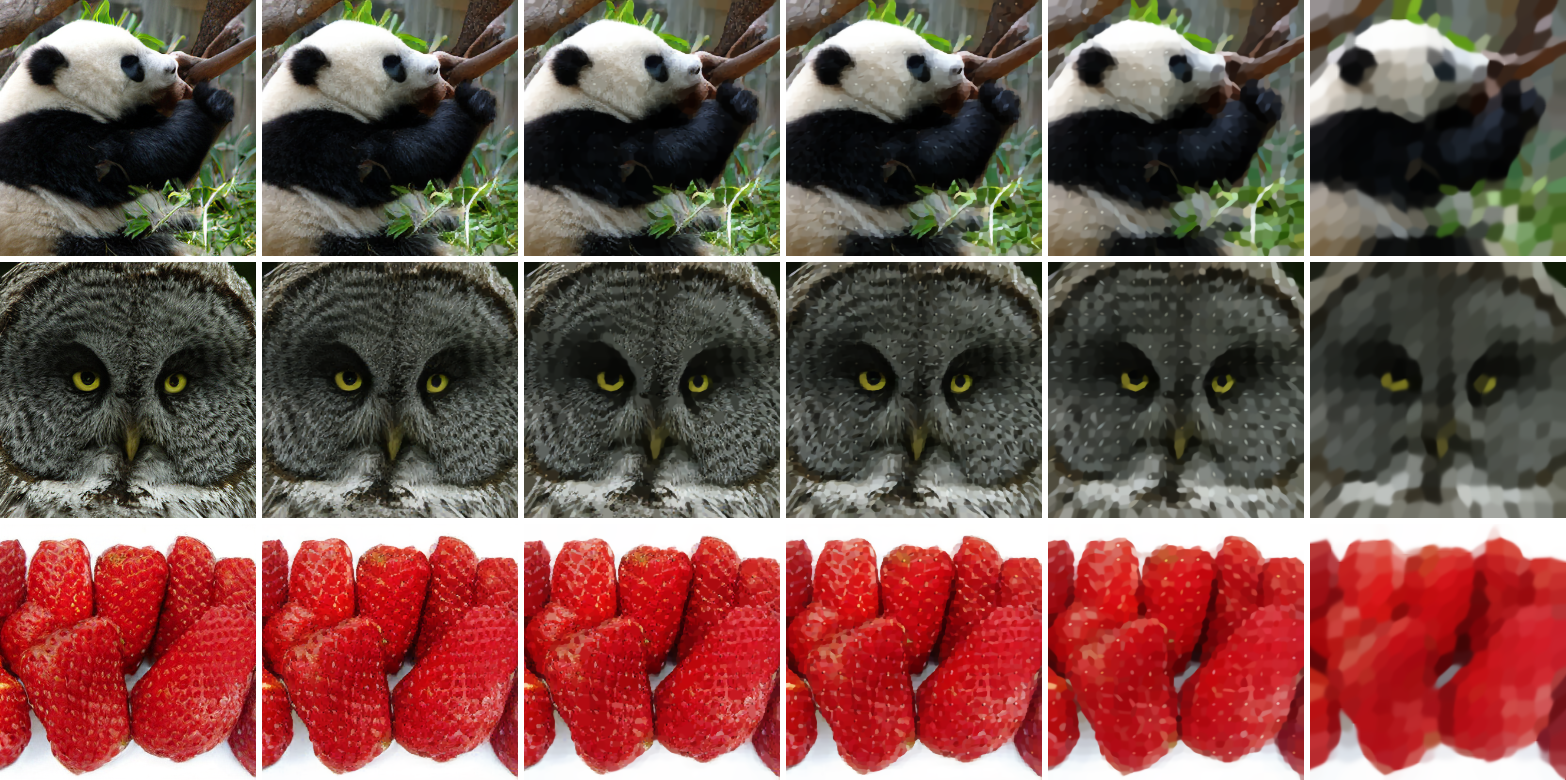}
  \vspace{-6pt}
  \caption{\textbf{Same latents, two decoders.} Identical LightningDiT-XL latents decoded by VA-VAE's pixel decoder and our $10.14\mathrm{M}$ explicit decoder. At $16\mathrm{k}$ ours stays close to the pixel CNN on fur, feathers, and seeds; one pass yields every coarser level.}
  \label{fig:in1k_gen_lod}
  \vspace{-3pt}
\end{figure}

\begin{table}[!tb]
  \vspace{-8pt}
  \centering
  \footnotesize
  \renewcommand{\arraystretch}{0.88}
  \setlength{\tabcolsep}{4pt}
  \caption{\textbf{Under a fixed prior, Base \ours{} trails pixel generation by $0.22$ FID on AFHQ, and single-stage decoding runs $5\times$ faster than Two-Stage.} Matched $43.1\mathrm{M}$ SiT priors, $20\mathrm{k}$ samples, $16\mathrm{k}$ primitives; Two-Stage fits 2DGS to Pixel-Gen samples. Best per group in red.}
  \label{tab:stage2_afhq}
  \vspace{-4pt}
  \begin{tabular}{lccc}
    \toprule
    \textbf{Pipeline} & \textbf{AE params} & \textbf{FID$\downarrow$} & \textbf{ms$\downarrow$} \\
    \midrule
    \multicolumn{4}{l}{\textit{AFHQ-256, vs.\ held-out test ($N{=}1{,}468$)}} \\
    Pixel-Gen & 25.5M & \best{15.21} & 1.74 \\
    Two-Stage (Pixel-Gen + 2DGS fit) & 50.8M & 16.57 & 4.78 \\
    \ours{} static-weight (Ours) & 25.32M & 16.40 & \best{0.93} \\
    \ours{} Base (Ours) & 25.32M & 15.43 & \best{0.93} \\
    \midrule
    \multicolumn{4}{l}{\textit{Imagenette-256, vs.\ val ($N{=}3{,}925$)}} \\
    Pixel-Gen & 25.5M & 34.26 & 1.73 \\
    Two-Stage (Pixel-Gen + 2DGS fit) & 50.8M & 40.01 & 4.79 \\
    \ours{} static-weight (Ours) & 25.32M & \best{33.70} & \best{0.96} \\
    \bottomrule
  \end{tabular}
  \vspace{1pt}
  \begin{minipage}{\linewidth}\scriptsize\centering
  ms ($B{=}64$): decode + render; Two-Stage includes the 2DGS fit.
  \end{minipage}
  \vspace{-6pt}
\end{table}

\begin{table}[t]
  \centering
  \scriptsize
  \renewcommand{\arraystretch}{0.76}
  \setlength{\aboverulesep}{1.2pt}\setlength{\belowrulesep}{1.2pt}
  \setlength{\tabcolsep}{1.8pt}
  \caption{\textbf{ROI reallocation beats an equal-budget foveated pixel crop over the full image.} Base \ours{} on $1\mathrm{k}$ ImageNet-1K val images (central $96^2$ ROI). Foveated Pixel retains the same float count from VA-VAE; Seam is border jump / interior diff.\ ($1.00$ GT). Better of Foveated Pixel and ROI $100\times$ in red. }
  \label{tab:roi_realloc}
  \vspace{-4pt}
  \resizebox{\linewidth}{!}{%
  \begin{tabular}{llccccc}
    \toprule
    & & \multicolumn{3}{c}{\textbf{ROI}} & \multicolumn{1}{c}{\textbf{Full}} & \\
    \cmidrule(lr){3-5}\cmidrule(lr){6-6}
    \textbf{$K$} & \textbf{Cut} & \textbf{PSNR$\uparrow$} & \textbf{LPIPS$_\text{A}\!\downarrow$} & \textbf{LPIPS$_\text{V}\!\downarrow$} & \textbf{PSNR$\uparrow$} & \textbf{Seam$\,{\to}1$} \\
    \midrule
    \multirow{3}{*}{$1\mathrm{k}$} & Foveated Pixel & \best{25.70} & 0.1759 & \best{0.1998} & 21.78 & 2.35 \\
    & Uniform tree (Ours) & 24.10 & 0.1724 & 0.4170 & 24.84 & 1.07 \\
    & ROI $100\times$ (Ours) & 25.64 & \best{0.0597} & 0.2768 & \best{22.83} & \best{0.80} \\
    \midrule
    \multirow{3}{*}{$2\mathrm{k}$} & Foveated Pixel & 25.85 & 0.1647 & \best{0.1834} & 22.86 & 2.13 \\
    & Uniform tree (Ours) & 24.54 & 0.1197 & 0.3851 & 25.33 & 1.02 \\
    & ROI $100\times$ (Ours) & \best{26.11} & \best{0.0353} & 0.1958 & \best{24.27} & \best{0.76} \\
    \midrule
    \multirow{3}{*}{$4\mathrm{k}$} & Foveated Pixel & 25.61 & 0.0399 & \best{0.1057} & 23.94 & 1.21 \\
    & Uniform tree (Ours) & 26.49 & 0.0538 & 0.2872 & 27.21 & 0.93 \\
    & ROI $100\times$ (Ours) & \best{26.45} & \best{0.0305} & 0.1698 & \best{26.34} & \best{0.84} \\
    \bottomrule
  \end{tabular}}
\end{table}

\begin{table*}[t]
  \centering
  \scriptsize
  \renewcommand{\arraystretch}{0.95}
  \setlength{\aboverulesep}{2pt}\setlength{\belowrulesep}{2pt}
  \caption{\textbf{Ablations on AFHQ-256 val ($N{=}1{,}446$).} \textbf{(a)}~Coverage safeguards (Darken: mean darkening where $D{<}1$); \texttt{(e)}/\texttt{(f)} resume \texttt{(a)}/\texttt{(d)}. \textbf{(b)}~Progressive annealing, leaf $\mathcal{L}_{\text{DINO}}$, and the spread term of Eq.~\eqref{eq:merge_cov}, trained from scratch (numbers: $\sigma_{\min}$). Base is the mean of two seeds; other rows use one seed.}
  \label{tab:pinhole_ablation}
  \vspace{1pt}
  \begin{minipage}[t]{0.47\textwidth}
    \centering
    \textbf{(a) Coverage safeguards ($K{=}16\mathrm{k}$)}\\[2pt]
    \setlength{\tabcolsep}{4pt}
    \begin{tabular}{lccc}
      \toprule
      \textbf{Configuration} & \textbf{rFID$\downarrow$} & \textbf{Pin.\ ($\times 10^{-4}$)$\downarrow$} & \textbf{Darken} \\
      \midrule
      \multicolumn{4}{l}{\textit{Short probe ($4{,}040$ steps)}} \\
      (a) clamped baseline & 7.63 & 10.35 & $+$0.0299 \\
      (b) + coverage norm. & 8.40 & 7.31 & $-$0.0021 \\
      (c) + bounded geom. & 8.38 & 3.60 & $-$0.0017 \\
      (d) + coverage floor & 8.85 & 1.05 & $-$0.0078 \\
      \midrule
      \multicolumn{4}{l}{\textit{Full adversarial training ($20.6\mathrm{k}$ steps)}} \\
      (e) unprotected GAN & 6.00 & 8.62 & $+$0.0201 \\
      (f) static, resumed, 0.70 & 7.02 & 1.07 & $-$0.0018 \\
      \bottomrule
    \end{tabular}
  \end{minipage}\hfill
  \begin{minipage}[t]{0.50\textwidth}
    \centering
    \textbf{(b) Schedule, DINO distillation, and merge spread ($20.6\mathrm{k}$ steps)}\\[2pt]
    \setlength{\tabcolsep}{4pt}
    \begin{tabular}{lcccc}
      \toprule
      & \multicolumn{2}{c}{\textbf{$K{=}16\mathrm{k}$}} & \textbf{$4\mathrm{k}$ tree} & \textbf{$1\mathrm{k}$ tree} \\
      \cmidrule(lr){2-3}\cmidrule(lr){4-4}\cmidrule(lr){5-5}
      \textbf{Configuration} & \textbf{rFID$\downarrow$} & \textbf{Pin.\ ($\times 10^{-4}$)$\downarrow$} & \textbf{LPIPS$\downarrow$} & \textbf{LPIPS$\downarrow$} \\
      \midrule
      (g) static-weight, 0.55 & 6.93 & 1.03 & 0.0496 & 0.1303 \\
      (h) progressive, 0.70 & 5.75 & 0.22 & 0.0567 & 0.1902 \\
      (i) Base, 0.55 (Ours) & 5.82 & 0.36 & 0.0548 & 0.1842 \\
      \midrule
      (j) w/o $\mathcal{L}_{\text{DINO}}$ & 8.96 & 0.34 & 0.0540 & 0.1672 \\
      (k) w/o spread, Eq.~\eqref{eq:merge_cov} & 5.51 & 0.002 & 0.1227 & 0.3602 \\
      \bottomrule
    \end{tabular}
  \end{minipage}
  \vspace{1pt}
\end{table*}

\subhead{Our decoder drops into a pretrained XL prior without retraining the prior.}
We train only our decoder on the frozen VA-VAE encoder and decode the samples of the public LightningDiT-XL prior unchanged, so only the decoder differs (Table~\ref{tab:stage2_in1k}, middle; Fig.~\ref{fig:in1k_gen_lod}).
Our $10.14\mathrm{M}$ decoder reaches $1.73$ FID-50K; about two thirds of its gap to VA-VAE's pixel decoder comes from the explicit interface, and the rest from the smaller decoder and shorter schedule.
The same pass also returns every LoD, ROI cut, and analytic transform.

\subhead{Base \ours{} also generates with a prior trained on one GPU.}
With its own encoder and an 80-epoch SiT-B/1 prior, Base \ours{} generates with $0.0030\%$ pinholes (Table~\ref{tab:stage2_in1k}, bottom).
Its gap to VA-VAE comes from both our KL-free encoder and the explicit interface (App.~\ref{app:recon}).

\subhead{Single-stage decoding skips the fitting step.}
With a fixed $43.1\mathrm{M}$ SiT prior, \ours{} stays close to pixel generation on AFHQ and Imagenette (Table~\ref{tab:stage2_afhq}).
Two-Stage instead fits 2DGS to the generated pixels.
At the same static weights, this fit costs no measurable FID on AFHQ but $6.31$ FID on Imagenette, so Base's lead over Two-Stage on AFHQ comes from progressive supervision.
\ours{} needs no fit, halves the autoencoder, and decodes $5\times$ faster.

\subsection{Control after Decoding}
\label{sec:exp_control}

Once decoded, the merge tree turns every budget change or ROI shift into a millisecond re-cut of the same primitive set, and an affine edit maps its parameters in closed form.

\subhead{Merging, not deleting, keeps coarse budgets hole-free.}
Dropping primitives without the merge tree tears up to $16.09\%$ pinholes at $K{=}1\mathrm{k}$, whereas tree cuts keep pinholes ${\le}0.0153\%$ (Table~\ref{tab:exp33_gram}).
A parent conserves the mass, mean, and spread of its four children (Eq.~\ref{eq:merge_cov}), so it covers the same area; deleting a leaf removes its coverage.
GPU-parallel cuts take under $1\,\mathrm{ms/img}$, and the priority $S_p$ (Eq.~\ref{eq:desc_priority}) beats local variance in LPIPS (Table~\ref{tab:gpu_cut_sp}).

\begin{figure}[t]
  \centering
  \makebox[\linewidth]{%
    \makebox[0.25\linewidth][c]{\tiny\textbf{GT}}%
    \makebox[0.25\linewidth][c]{\tiny\textbf{Foveated Pixel}}%
    \makebox[0.25\linewidth][c]{\tiny\textbf{Uniform Tree (Ours)}}%
    \makebox[0.25\linewidth][c]{\tiny\textbf{ROI $100\times$ (Ours)}}%
  }\\[1pt]
  \includegraphics[width=\linewidth]{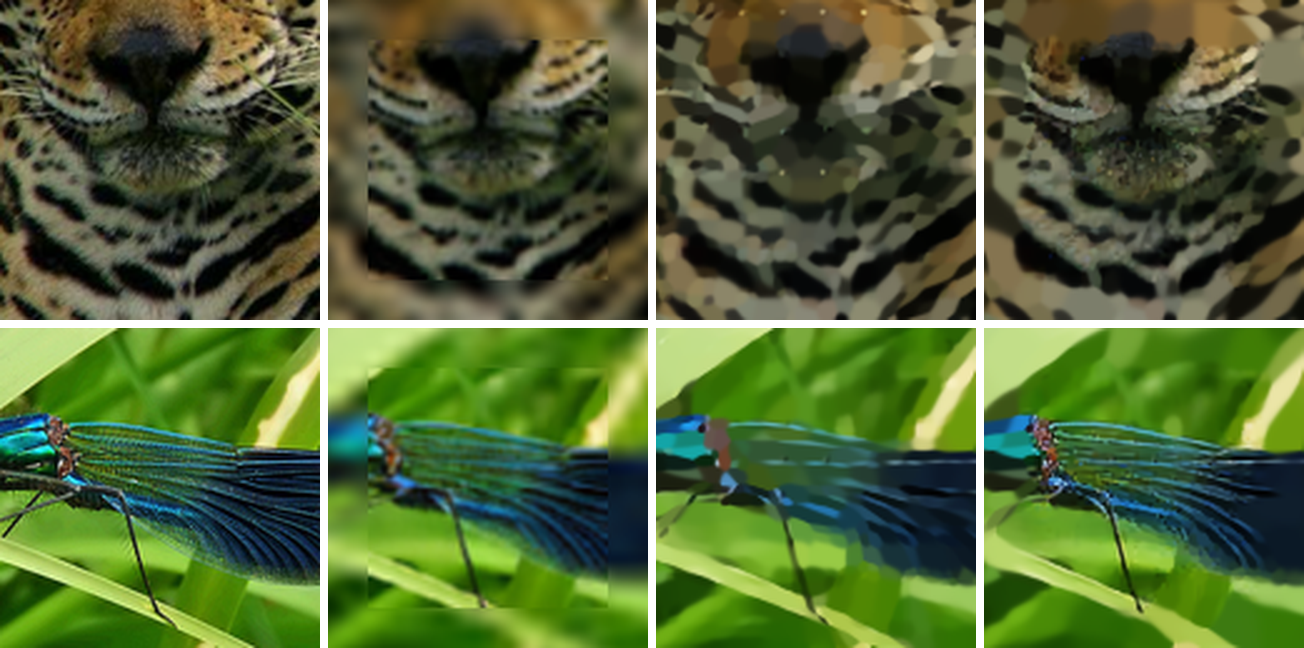}
  \vspace{-14pt}
  \caption{\textbf{ROI reallocation leaves no seam ($K{=}2{,}048$).} $2.5{\times}$ zoom of the central $96^2$ ROI on ImageNet-1K val \texttt{14505} and \texttt{16017}, at equal float budget. The pasted foveated crop shows a box seam (Seam $2.09$/$2.36$); the ROI cut moves $1{,}442$--$1{,}590$ primitives into the ROI with no border.}
  \label{fig:roi_visual}
\end{figure}

\subhead{Budget moves to the ROI without seams.}
Table~\ref{tab:roi_realloc} and Fig.~\ref{fig:roi_visual} compare ROI cuts with equal-float foveated VA-VAE crops.
Inside the ROI, the ROI cut matches or beats the pixel crop in PSNR and LPIPS$_\text{A}$, but the pixel crop keeps a lower LPIPS$_\text{V}$.
Over the full image, the ROI cut beats the foveated crop but trails the uniform cut, because the background coarsens.
An ROI cut only changes which nodes expand, and coarser parents still cover the rest, so no seam appears; a foveated crop pastes two rasters and leaves a step that feathering only blurs.
Each re-cut takes at most $1.41\,\mathrm{ms/img}$.

\subhead{Affine edits need no resampling.}
Eq.~\eqref{eq:affine_equiv} maps Gaussian parameters in closed form, so an edit is exact and invertible, and pixels are sampled only once, at the final rasterization.
On 500 ImageNet-1K images with $512^2$ ground-truth edits, Base \ours{}'s analytic edits and direct $512^2$ renders stay within $0.06\,$dB of Lanczos-3 resampling of its own raster (Tables~\ref{tab:affine_single} and~\ref{tab:affine_imagenet}).

\subsection{Ablations}
\label{sec:exp_diag}

\subhead{Each coverage safeguard removes part of the pinholes.}
Added one at a time (Table~\ref{tab:pinhole_ablation}, \texttt{(a)}--\texttt{(d)}), coverage-normalized splatting removes the dark bias of compositing over black, bounded geometry rules out slivers, and the coverage floor removes most remaining pinholes.
Under full adversarial training (\texttt{(e)} to \texttt{(f)}), the safeguards cut pinholes $8.1\times$ at a cost of $1.0$ rFID.

\subhead{The schedule, DINO distillation, and merge spread each matter.}
In matched runs \texttt{(g)}--\texttt{(k)}, progressive annealing lowers $16\mathrm{k}$ rFID and pinholes but raises coarse LPIPS: heavy early coarse weights make the leaves form a coherent tree, and annealing returns capacity to the leaves.
Removing leaf $\mathcal{L}_{\text{DINO}}$ gives the worst $16\mathrm{k}$ rFID.
Without the spread term of Eq.~\eqref{eq:merge_cov}, parents are too small to cover their children, so coarse renders break into dots and coarse LPIPS doubles.

\section{Limitations}
\label{sec:limitations}

Smooth Gaussian kernels on $f{=}16$ latents leave fine text and distant faces slightly softer than pixel decoders, which contributes to the rFID and FID gap in Sec.~\ref{sec:exp_stage1}.
Our ImageNet-1K runs use a single seed, and single-image ($B{=}1$) adaptive pruning still takes $6.15$--$6.22\,\mathrm{ms}$.
The decoder anchors leaves on a fixed $128^2$ lattice for $256^2$ images; higher native resolutions and localized primitive editing remain open.

\section{Conclusion}
\label{sec:conclusion}

\textcolor{iccvblue}{\emph{``Can a standard latent generator skip the pixel decoder and decode straight into explicit Gaussians?''}}
A naive explicit decoder fails in three ways: pinholes, holes, and block mosaics.
\ours{} fixes them with coverage-safe splatting, a nested merge tree, and progressive supervision, and replaces the pixel decoder with a lightweight GPMM and an analytic rasterizer.
In both reconstruction and generation, it performs comparably at $27.27\,$dB PSNR and $1.73$ FID-50K with significantly lower decoding cost and memory, and it drops into a pretrained LightningDiT-XL prior without retraining.
As a by-product, every sample can be re-budgeted, refocused, and transformed in milliseconds without decoding again.
Because only the decoder changes, we expect the recipe to carry over to other continuous latent spaces and higher resolutions; we leave this to future work.
We hope explicit Gaussians become a practical output for interactive generation and graphics.

\FloatBarrier
\raggedbottom
{\small
\bibliographystyle{ieeetr}
\bibliography{references}
}

\clearpage
\onecolumn
\appendix
\makeatletter\setlength{\@fptop}{0pt}\setlength{\@fpsep}{10pt}\setlength{\@fpbot}{0pt plus 1fil}\makeatother
\newlength{\apw}\newlength{\aplabh}
\newcommand{\apcol}[2]{\makebox[\dimexpr\apw/#1\relax][c]{\scriptsize\textbf{#2}}}
\newcommand{\aprow}[2]{\parbox[c][#1][c]{1.3em}{\centering\rotatebox{90}{\scriptsize\textbf{#2}}}}

\noindent\textbf{Appendix Overview.} This supplement provides full implementation details, extended benchmarks, and visual galleries:
\begin{itemize}[leftmargin=1.4em,itemsep=1pt,topsep=3pt,parsep=0pt]\small
  \item \textbf{Appendix~\ref{app:protocol} (Protocol):} Gaussian parameterization, full cutting procedure (Algorithm~\ref{alg:nestgs_full}), losses, training recipes (Table~\ref{tab:hparams}), and evaluation protocol.
  \item \textbf{Appendix~\ref{app:cost} (Decoder Efficiency):} Uncontended A800 latency/VRAM table across all timed baselines (Table~\ref{tab:decoder_cost}).
  \item \textbf{Appendix~\ref{app:recon} (Reconstruction \& Generation Supplement):} Fidelity decomposition, held-out SSIM/VGG LPIPS (Table~\ref{tab:heldout_ssim_vgg}), and feed-forward 2DGS comparison (Table~\ref{tab:nongen_2dgs}).
  \item \textbf{Appendix~\ref{app:control} (Post-Decoding Control):} Merge-tree cuts vs.\ non-tree dropping and GPU-parallel $S_p$ (Tables~\ref{tab:exp33_gram}--\ref{tab:gpu_cut_sp}), ROI reallocation (Table~\ref{tab:roi_imagenet_full}), and analytic affine tests (Tables~\ref{tab:affine_single}--\ref{tab:affine_imagenet}).
  \item \textbf{Appendix~\ref{app:nesting_lod} (Ablation Supplement):} Multi-level supervision trade-off (Table~\ref{tab:nesting_tax}, Fig.~\ref{fig:nesting_tax}).
  \item \textbf{Appendix~\ref{app:internals} (Qualitative Gallery):} $4{\times}6$ ImageNet-1K $16\mathrm{k}$ generation gallery (Fig.~\ref{fig:gen_gallery_in1k}).
  \item \textbf{Appendix~\ref{app:positioning} (Capability Positioning):} Qualitative capability matrix across 2024--2026 2DGS, Gaussian tokenizer, and progressive generative frameworks (Table~\ref{tab:positioning}).
\end{itemize}
\vspace{4pt}

\section{Implementation and Evaluation Protocol}
\label{app:protocol}

\subhead{Datasets and splits.}
ImageNet-1K~\cite{deng2009imagenet} uses all $1{,}281{,}167$ training images with ADM center crops (PIL \texttt{BOX} half-resizes, then a bicubic resize to $256^2$) and all $50{,}000$ validation images for Stage-1 evaluation.
AFHQ-256~\cite{choi2020starganv2} uses $11{,}716 / 1{,}446 / 1{,}468$ train/val/test images, and Imagenette-256~\cite{howard2019imagenette} uses $9{,}469 / 3{,}925$ train/val images.
Controlled Stage-2 runs on AFHQ and Imagenette pool $20\mathrm{k}$ samples across $2{\times}3$ seeds, with CFG $1.5$ on AFHQ ($1.25$ for leaf-only) and $4.0$ on Imagenette.

\subhead{Gaussian parameterization.}
The encoder $E$ ($15.15\mathrm{M}$ parameters; no KL term, affine-free token LayerNorm, latent noise) maps $x\in[0,1]^{3\times256\times256}$ to $z\in\RR^{32\times16\times16}$. It has five stages of widths $(64,128,256,384,384)$, each with two GroupNorm--SiLU residual blocks and a stride-2 convolution between stages, then self-attention at $16^2$ and a $1{\times}1$ projection to $32$ channels. The decoder mirrors it: a $3{\times}3$ convolution to $384$ channels, self-attention at $16^2$, a first stage of width $384$ at $16^2$ (two residual blocks, no upsampling), followed by three stages of widths $(256,160,96)$ reaching $128^2$, each with an inter-stage $2{\times}$ nearest-neighbor upsampling, a $3{\times}3$ convolution, and two residual blocks, then a $1{\times}1$ convolution to the $9$ leaf parameters.
The decoder $D_{\text{dec}}$ ($10.14\mathrm{M}$) predicts $128{\times}128$ leaf Gaussians anchored at the centers $\mathbf{u}_i = \big((c{+}0.5)\Delta,\,(r{+}0.5)\Delta\big)$ of stride-$\Delta{=}2\,$px cells ($c,r\in\{0,\dots,127\}$). A $0.03\mathrm{M}$ train-only projector $P_{\text{vf}}$ brings Base training to $25.32\mathrm{M}$ parameters.
Each leaf is bounded as follows, with $\rho_{\max}{=}4$, $\sigma_{\min}{=}0.55\,$px, and per-axis clipping to $[0,W]\times[0,H]$ ($W{=}H{=}256$ at $256^2$):
\begin{align*}
  \boldsymbol{\mu}_i &= \mathrm{clip}_{[0,W]\times[0,H]}\big(\mathbf{u}_i + 1.5\Delta\tanh(\mathbf{o}_i)\big), &
  \bar{\sigma}_i &= \sigma_{\min} + \min\big(\mathrm{softplus}(\tilde{s}_i),\,32{-}\sigma_{\min}\big), \\
  \rho_i &= \exp\big(\tfrac12\ln\rho_{\max}\tanh\tilde{r}_i\big), &
  \sigma_{1,2} &= \mathrm{clip}\big(\bar{\sigma}_i\rho_i^{\pm1},\,\sigma_{\min},\,32\big), \\
  \boldsymbol{\Sigma}_i &= \mathbf{R}(\theta_i)\,\mathrm{diag}(\sigma_1^2,\sigma_2^2)\,\mathbf{R}(\theta_i)^\top, &
  \mathbf{c}_i &= \mathrm{sigmoid}(\tilde{\mathbf{c}}_i), \\
  a_i &= \exp\big(\mathrm{clip}(\tilde{\alpha}_i{+}\ln4,\,\ln4{-}2,\,\ln4{+}2)\big), &
  \phi_i(\mathbf{p}) &= a_i\exp\!\big(-\tfrac12(\mathbf{p}-\boldsymbol{\mu}_i)^\top\boldsymbol{\Sigma}_i^{-1}(\mathbf{p}-\boldsymbol{\mu}_i)\big).
\end{align*}
The rotation $\theta_i$ is an unconstrained decoder output. Each $\phi_i$, truncated to its $3\sigma$ box, is the weight $w_i(\mathbf{p})$ of Eq.~\eqref{eq:unclamped_splat}. The merge tree and adaptive pruning use the continuous mass $m_j$, the merged amplitude $a_p$, the local child-spread priority $s(p)$, and the zero-parameter descendant-aware priority $S_p$ (with $S_{\text{leaf}}{=}0$, accumulated in the same bottom-up $O(N)$ merge pass):
\begin{align*}
  m_j &= 2\pi a_j\sqrt{\det\boldsymbol{\Sigma}_j}, &
  a_p &= M_p\,/\,\big(2\pi\sqrt{\det\boldsymbol{\Sigma}_p}\big), \\
  s(p) &= \textstyle\sum_{j\in\textsc{Children}(p)} m_j\,\|\mathbf{c}_j-\mathbf{c}_p\|_2^2, &
  S_p &= \textstyle\sum_{j\in\textsc{Children}(p)}\big(S_j + m_j\,\|\mathbf{c}_j-\mathbf{c}_p\|_2^2\big) .
\end{align*}
To prune to any integer budget $K\in[256,16{,}384]$, each full $2{\times}2$ split adds $3$ Gaussians. \textsc{PartialSplit} replaces the next parent: a remainder of $1$ moment-merges its upper and its lower child pair, and a remainder of $2$ keeps the two upper children and moment-merges the lower pair. In batched inference, GPU-parallel vectorized tree cutting computes priorities, selects the exact active cut, and gathers parameters entirely on GPU without CPU heap transfers (verified on $500$ images in Table~\ref{tab:gpu_cut_sp}). A uniform cut between two levels splits the parents of the coarser level breadth-first in bit-reversed Morton order, which spreads the splits evenly over the canvas (invoking the same \textsc{PartialSplit} rule on the next parent when $(K{-}|\mathcal{G}^{(\ell_K)}|)\bmod 3 \in \{1,2\}$). A node lies in the ROI $\Omega$ when its dyadic grid cell at its level intersects $\Omega$.

\begin{algorithm}[!ht]
  \caption{Full merge-tree decoding and LoD/ROI cut, with the uniform path and partial splits}
  \label{alg:nestgs_full}
  \footnotesize
  \begin{algorithmic}[1]
    \REQUIRE Latent $z$, $K{\in}[256, 16{,}384]$, optional ROI $\Omega$, affine $(\mathbf{A},\mathbf{b})$
    \ENSURE Rendered image $\hat{I}$ and active primitive set $\mathcal{A}$
    \STATE $\mathcal{G}^{(3)} \leftarrow \mathrm{GPMM}(z)$ \hfill $\triangleright$ single-pass $128^2$ bounded leaves
    \FOR{$\ell = 2$ \textbf{down to} $0$}
      \STATE $\mathcal{G}^{(\ell)} \leftarrow \textsc{Merge2x2}(\mathcal{G}^{(\ell+1)})$ \hfill $\triangleright$ moment-conserving (Eq.~\ref{eq:merge_cov})
    \ENDFOR
    \IF{uniform cut \textbf{and} $K{=}|\mathcal{G}^{(\ell_K)}|$ ($\ell_K{=}\lfloor\log_4(K/256)\rfloor$)}
      \STATE $\mathcal{A} \leftarrow \mathcal{G}^{(\ell_K)}$ \hfill $\triangleright$ $O(1)$ fixed-level cut ($|\mathcal{G}^{(\ell_K)}|{\le}K$)
    \ELSIF{uniform cut ($r{=}(K{-}|\mathcal{G}^{(\ell_K)}|)\bmod 3$)}
      \STATE $\mathcal{A} \leftarrow \textsc{UniformMortonSplit}(\mathcal{G}^{(\ell_K)}, K)$ \hfill $\triangleright$ \textsc{PartialSplit} if $r{\in}\{1,2\}$
    \ELSE
      \STATE $\mathcal{A} \leftarrow \mathcal{G}^{(0)}$
      \STATE $\mathcal{H} \leftarrow \textsc{MaxHeap}\{\textsc{Priority}(p,\Omega) : p \in \mathcal{A}\}$ \hfill $\triangleright$ $\times 100$ if $p \cap \Omega \neq \varnothing$
      \WHILE{$|\mathcal{A}| + 3 \le K$ \textbf{and} $\mathcal{H} \neq \varnothing$}
        \STATE $p^\star \leftarrow \textsc{PopMax}(\mathcal{H})$ \hfill $\triangleright$ max descendant-aware color variance $S_p$ (Eq.~\ref{eq:desc_priority})
        \STATE $\mathcal{A} \leftarrow (\mathcal{A} \setminus \{p^\star\}) \cup \textsc{Children}(p^\star)$
        \FOR{\textbf{each} non-leaf $c \in \textsc{Children}(p^\star)$}
          \STATE $\textsc{Push}(\mathcal{H},\, \textsc{Priority}(c,\Omega),\, c)$
        \ENDFOR
      \ENDWHILE
      \STATE $\mathcal{A} \leftarrow \textsc{PartialSplit}(\mathcal{A},\, \mathcal{H},\, K)$ \hfill $\triangleright$ splits $\textsc{Top}(\mathcal{H})$ iff $|\mathcal{A}|{<}K$
    \ENDIF
    \IF{$(\mathbf{A}, \mathbf{b})$ is given}
      \STATE $\mathcal{A} \leftarrow \textsc{AffineTransform}(\mathcal{A},\, \mathbf{A},\, \mathbf{b})$ \hfill $\triangleright$ analytic (Eq.~\ref{eq:affine_equiv})
    \ENDIF
    \STATE \textbf{return} $\hat{I} \leftarrow \textsc{CoverageSafeSplat}(\mathcal{A})$ \hfill $\triangleright$ Triton render (Eq.~\ref{eq:unclamped_splat})
  \end{algorithmic}
\end{algorithm}

\subhead{GPU-parallel vectorized tree cutting.}
The GPU path reproduces the exact CPU max-heap expansion order without a heap. It ranks all $5{,}376$ internal nodes by priority (ROI weights multiplied by $100$ beforehand), sorts them by a radix key built from each node's three ancestor ranks, opens the first $\lfloor (K{-}256)/3\rfloor$ nodes in parallel, gathers the active frontier, and applies \textsc{PartialSplit} to the next node when $(K{-}256)\bmod 3\in\{1,2\}$. On all $500$ images of Table~\ref{tab:gpu_cut_sp}, it matches the CPU heap with zero node mismatches.

\subhead{Losses.}
The reconstruction and coverage terms of Eq.~\eqref{eq:ae_loss} are
\begin{align*}
  \mathcal{L}_{\text{rec}} &= \operatorname{mean}\sqrt{(\hat{I}-x)^2+10^{-6}} + 0.5\,\mathrm{MSE}(\hat{I},x) + 0.25\,L_1\big(\nabla_{\text{Sobel}}\hat{I},\,\nabla_{\text{Sobel}}x\big), \\
  \mathcal{L}_{\text{cov}}(D) &= \tfrac{1}{HW}\textstyle\sum_{\mathbf{p}}\max\big(0,\,0.8-D(\mathbf{p})\big)^2 .
\end{align*}
$\mathcal{L}_{\text{LPIPS}}^{(\ell)}$ is the AlexNet-backbone LPIPS perceptual distance~\cite{zhang2018lpips} between each level's render $\hat{I}^{(\ell)}$ and the ground truth $x$, with both inputs linearly rescaled from $[0,1]$ to $[-1,1]$. $\mathcal{L}_{\text{VF}}$ adapts the margin cosine and distance-matrix loss of VA-VAE ($m_1{=}0.5$, $m_2{=}0.25$) with a frozen DINOv3 ViT-L/16 and a fixed weight of $0.25$. $\mathcal{L}_{\text{DINO}}^{(3)} = \operatorname{mean}_j\big[1-\cos\big(f_j(\hat{I}^{(3)}),\,f_j(x)\big)\big]$, where $f_j$ is the $j$-th normalized final-layer patch token of the same frozen DINOv3 on ImageNet-normalized RGB; gradients flow through the leaf render. $\mathcal{L}_{\text{GAN}}^{(3)} = -\operatorname{mean} D_{\text{GAN}}(\hat{I}^{(3)})$ uses a PatchGAN $D_{\text{GAN}}$ with three stride-2 $4{\times}4$ convolutions ($64$, $192$, $384$ channels, LeakyReLU $0.2$) and a $4{\times}4$ logit head. $D_{\text{GAN}}$ trains with the hinge loss, Adam ($10^{-4}$, $\beta{=}(0, 0.99)$), and lazy R1 ($\gamma{=}10$, every $16$ steps). $w_{\text{gan}}(t)$ ramps linearly from $0$ to $0.015$ over the first $500$ steps after the GAN start in Table~\ref{tab:hparams}(a). Table~\ref{tab:hparams}(b) lists the level weights.

\subhead{Stage-1 optimization.}
All Stage-1 runs use AdamW (weight decay $10^{-4}$), a cosine learning rate from $3{\times}10^{-4}$ to $10^{-5}$, and an EMA of $0.995$. ImageNet-1K runs warm up for $2\mathrm{k}$ steps; AFHQ runs use batch $16$ without warmup. With probability $0.5$, the decoder sees the perturbed latent $z + 0.08\,\boldsymbol{\epsilon}$, $\boldsymbol{\epsilon}\sim\mathcal{N}(0,\mathbf{I})$, during training.

\begin{table}[!ht]
  \centering
  \footnotesize
  \renewcommand{\arraystretch}{1.05}
  \caption{\textbf{Training runs and level weights.} All runs use PyTorch 2.7.1, CUDA 12.6, and Triton 3.3.1, with BF16 networks and FP32 rasterization. After annealing starts, the coarse weights cosine-anneal from start to end values via $\tfrac12(1-\cos\pi\tau)$.}
  \label{tab:hparams}
  \textbf{(a) Training runs}\\[2pt]
  \setlength{\tabcolsep}{5pt}
  \begin{tabular}{lcccl}
    \toprule
    \textbf{Run} & \textbf{Params} & \textbf{GPUs} & \textbf{Steps (batch)} & \textbf{Schedule and notes} \\
    \midrule
    Base \ours{} (ImageNet-1K) & 25.32M & $2{\times}$A800, DDP & 200k (64), ${\approx}10$ ep. & anneal 100k$\to$200k; GAN from 120k; 14.2\,GiB/GPU; one seed \\
    AFHQ ablation runs (Table~\ref{tab:pinhole_ablation}) & 25.32M & $1{\times}$A800 & 20.6k (16) & anneal from 12k; GAN from 16k \\
    Drop-in (VA-VAE latents) & 10.14M & $1{\times}$A800 & 100k (64), ${\approx}5$ ep. & anneal 50k$\to$100k; GAN from 60k; no $\mathcal{L}_{\text{VF}}$ \\
    Pixel CNN (same size as ours) & 10.27M & $1{\times}$A800 & 100k (64), ${\approx}5$ ep. & GAN from 60k; as drop-in; pixel CNN head \\
    SiT-B/1 prior on Base latents & 130M & $1{\times}$A800 & 400k (256), 80 ep. & AdamW, lr $10^{-4}$, wd $0$, EMA $0.9999$ \\
    SiT-B/1 on VA-VAE latents & 130M & $1{\times}$A800 & 100k / 400k (256) & 20 / 80 ep.; as above \\
    \bottomrule
  \end{tabular}\\[6pt]
  \textbf{(b) Level weights in Eq.~\eqref{eq:ae_loss}}\\[2pt]
  \setlength{\tabcolsep}{8pt}
  \begin{tabular}{lcccc}
    \toprule
    \textbf{Weight} & \textbf{Level 3 (leaf, 16k)} & \textbf{Level 2 (4k)} & \textbf{Level 1 (1k)} & \textbf{Level 0 (256)} \\
    \midrule
    $\lambda_\ell$ start $\to$ end & $1.0\to1.0$ & $0.50\to0.10$ & $0.35\to0.05$ & $0.35\to0.03$ \\
    $\beta_\ell$ start $\to$ end & $0.35\to0.35$ & $0.15\to0.03$ & $0.10\to0.01$ & $0.05\to0.005$ \\
    \bottomrule
  \end{tabular}
\end{table}

\subhead{Prior protocol.}
Unlike vanilla SiT, our SiT-B/1 runs use LightningDiT-style logit-normal time sampling, QK-norm, a $2\mathrm{k}$-step warmup, gradient clipping at $1.0$, Heun-32 sampling, and per-run cached latent channel statistics instead of LightningDiT's external \texttt{latents\_stats.pt}.
We select CFG on $10\mathrm{k}$ draws against \texttt{train50k} and evaluate on fresh $50\mathrm{k}$ samples.
For the LightningDiT-XL (800-epoch) benchmark, we use the official weights with Euler-250, CFG $6.7$, timestep shift $0.3$, and CFG interval $0.11$ (official config: $0.125$), sharded losslessly in FP64 across two A800 GPUs. With these settings the VA-VAE pixel decoder reaches $1.28$ FID-50K, against $1.35$ reported in~\cite{yao2025vavae}.

\subhead{Evaluation references.}
ADM FID-50K uses the official OpenAI reference statistics, and \texttt{train50k}/\texttt{val50k} FID use \texttt{pytorch-fid}. Our 10-split IS uses a PyTorch port of the TF Inception head, which scores higher than the bias-free ADM head ($230.38$ vs.\ $219.28$ on Base 80-epoch $16\mathrm{k}$). On $5\mathrm{k}$ paired LightningDiT-XL latents, the bias-free head gives the same ranking as Table~\ref{tab:stage2_in1k}: VA-VAE $207.7$, same-size pixel CNN $201.9$, \ours{} Drop-In $16\mathrm{k}$ $196.7$, and Adaptive $8\mathrm{k}$ $181.6$. Literature rows report published numbers; REPA-E cites arXiv v3 Table~9 (class-balanced sampling), and VAR-d30-re uses rejection sampling.

\subhead{Matched pixel CNN control.}
The control keeps everything of our drop-in decoder (frozen VA-VAE encoder, latent standardization, $16{\to}32{\to}64{\to}128$ trunk, $100\mathrm{k}$-step schedule, latent noise, and leaf losses) and changes only the final head: instead of $128^2$ Gaussians, a $2{\times}$ upsampling, a residual block, and a $1{\times}1$ convolution predict RGB at $256^2$. This adds $1.3\%$ parameters ($10.27\mathrm{M}$) and $47.8\%$ compute ($26.1$ vs.\ $17.7$ GMACs), and the $256^2$ activations explain its $2.52\times$ higher peak memory. It has no coarse-level or coverage losses.

\section{Decoder Efficiency}
\label{app:cost}

Table~\ref{tab:decoder_cost} gives the unified uncontended single-A800 benchmark behind the latency and memory numbers in Sec.~\ref{sec:exp_stage1}; speedups use the unrounded 5-repeat medians. For context, the LightningDiT-XL prior of Table~\ref{tab:stage2_in1k} runs $250$ Euler steps with CFG per sample, and our compact SiT-B/1 Heun-32 prior ($B{=}32$) takes $46.63\,\mathrm{ms/img}$ ($656\,$MiB peak VRAM), so in one-shot generation the decoder is a small part of total latency, whereas its $4.61\times$ lower VRAM directly cuts end-to-end peak memory and its speed matters most when one decode is batched or repeatedly re-cut, refocused, or transformed (Sec.~\ref{sec:exp_control}).
For end-to-end reconstruction timing (encode + decode + rasterize) on 100 ImageNet-1K validation images at $B{=}1$, Base \ours{} runs in $8.74\,\mathrm{ms/img}$ ($27.73\,$dB). GaussianImage and Image-GS need $41.7\,\mathrm{s}$ and $83.8\,\mathrm{s}$ per image at $16\mathrm{k}$ Gaussians, so \ours{} is $4{,}776\times$--$9{,}591\times$ faster.

\begin{table}[!htbp]
  \centering
  \footnotesize
  \renewcommand{\arraystretch}{0.98}
  \setlength{\tabcolsep}{3.8pt}
  \caption{\textbf{Unified uncontended NVIDIA A800 80GB decoder latency and peak VRAM} (BF16 neural decoder, FP32 rasterizer, one fresh process per config without allocator caps, 20 warmup + 5 repeats, median CUDA-event ms/img; encoding and prior sampling excluded). For \ours{} $16\mathrm{k}$, inner Triton raster arithmetic is $0.015\,$GFLOPs/img ($0.04\%$ of neural FLOPs). Best in red, second best in blue.}
  \label{tab:decoder_cost}
  \resizebox{\textwidth}{!}{%
  \begin{tabular}{lccccc}
    \toprule
    \textbf{Decoder ($256^2$ output)} & \textbf{Dec.\ Params} & \textbf{$B{=}1$ ms$\downarrow$} & \textbf{$B{=}32$ ms$\downarrow$} & \textbf{$B{=}32$ VRAM$\downarrow$} & \textbf{Speedup ($B{=}32$)} \\
    \midrule
    Pixel CNN (same size as ours) & \runnerup{10.27M} & 3.578 & 1.265 & 2,174\,MiB & $1.45\times$ slower ($1.74\times$ vs.\ Drop-In)$^\dagger$ \\
    SoftVQ-VAE (L-64)~\cite{chen2025softvq} & --- & 10.017 & 2.712 & 1,259\,MiB & $3.11\times$ slower \\
    TiTok-S-128~\cite{yu2024titok} & --- & 10.921 & 3.848 & 5,291\,MiB & $4.42\times$ slower \\
    VA-VAE (f16d32)~\cite{yao2025vavae} & 41.42M & 11.429 & 4.909 & 3,673\,MiB & $5.64\times$ slower \\
    SVG (DINOv3-S/16+)~\cite{shi2025svg} & --- & 11.753 & 4.943 & 3,687\,MiB & $5.68\times$ slower \\
    VAR-VAE~\cite{tian2024var} & 64.83M & 14.419 & 6.433 & 5,254\,MiB & $7.39\times$ slower \\
    GPSToken-S64~\cite{gpstoken2025} & 33.02M & 14.234 & 11.703 & 7,759\,MiB & $13.44\times$ slower \\
    GPSToken-M128~\cite{gpstoken2025} & 33.02M & 15.198 & 11.722 & 7,759\,MiB & $13.46\times$ slower \\
    GPSToken-L256~\cite{gpstoken2025} & 33.09M & 14.296 & 11.874 & 7,768\,MiB & $13.63\times$ slower \\
    \midrule
    \ours{} Base ($K{=}16\mathrm{k}$, tree wrap, Ours) & \best{10.14M} & \best{3.314} & 0.871 & \best{797\,MiB} & $1.00\times$ (ref) \\
    \ours{} Drop-In ($K{=}16\mathrm{k}$, leaf-only, Ours) & \best{10.14M} & \runnerup{3.397} & \best{0.727} & \runnerup{862\,MiB}$^\P$ & $1.20\times$ faster \\
    \ours{} Tree $4\mathrm{k}$ (Ours) & \best{10.14M} & 3.715 & \runnerup{0.846} & \best{797\,MiB} & $1.03\times$ faster \\
    \ours{} Adaptive $8\mathrm{k}$ (GPU-parallel, Ours)$^\diamond$ & \best{10.14M} & 6.152$^\diamond$ & 0.921 & \best{797\,MiB}$^\diamond$ & $1.06\times$ slower \\
    \bottomrule
  \end{tabular}}
  \vspace{1pt}
  \begin{minipage}{\textwidth}\scriptsize
  $^\P$Drop-In ($862\,$MiB) exceeds Base ($797\,$MiB) because its wrapper standardizes latents and unpacks parameters in FP32. $^\diamond$GPU-parallel cut from Table~\ref{tab:gpu_cut_sp} ($B{=}1$: $6.15\,\mathrm{ms}$ for $s(p)$, $6.22\,\mathrm{ms}$ for $S_p$); tree cutting adds no peak VRAM. $^\dagger$Parentheses: relative to Drop-In $16\mathrm{k}$ ($0.727\,\mathrm{ms}$). Moving the pixel CNN's $1{\times}1$ projection before upsampling gives $1.132\,\mathrm{ms}$ at $B{=}32$.
  \end{minipage}
\end{table}
\section{Reconstruction and Generation Supplement}
\label{app:recon}

\subhead{Fidelity attribution and generation breakdown.}
\emph{Stage-1 rFID and pinholes.} Base \ours{} reaches $1.17$ rFID ($0.0087\%$ $16\mathrm{k}$ pinholes) against $0.29$ and $0.28$ for VA-VAE and REPA-E. Freezing VA-VAE's encoder and training only our $10.14\mathrm{M}$ explicit decoder ($100\mathrm{k}$ steps) lowers rFID to $0.94$ ($0.0171\%$ $16\mathrm{k}$ pinholes; adaptive $8\mathrm{k}$: rFID $3.55$, PSNR $25.87\,$dB), while the matched $10.27\mathrm{M}$ pixel CNN reaches $0.61$. The $0.88$ rFID gap to VA-VAE thus splits into $0.32$ from the smaller decoder and shorter schedule ($0.29{\to}0.61$), $0.33$ from the explicit interface ($0.61{\to}0.94$), and $0.23$ from our encoder and recipe ($0.94{\to}1.17$).
\emph{Stage-2 ImageNet-1K decomposition.} After 20 epochs of SiT-B/1 at fixed CFG $2.5$, Base trails VA-VAE by $5.29$ FID-50K ($13.09$ vs.\ $7.80$) while the two decoders tie on $5\mathrm{k}$ paired latents ($13.20$ vs.\ $13.14$ FID-5k against the ADM reference; $13.63$ vs.\ $13.64$ on \texttt{val50k}), showing that our KL-free encoder (regularized only by latent noise and $\mathcal{L}_{\text{VF}}$) dominates early prior convergence. After 80 epochs at each prior's selected CFG, the $1.04$ ADM FID-50K gap decomposes into $0.09$ from the compact decoder and $100\mathrm{k}$ schedule ($4.38{\to}4.47$), $0.56$ from explicit multi-LoD decoding ($4.47{\to}5.03$), and $0.39$ from the end-to-end encoder and its prior ($5.03{\to}5.42$). On \texttt{val50k} the three steps are $0.05 / 0.41 / 1.28$ (encoder-dominated); at matched CFG $1.5$, Base scores $8.87$ FID-50K (widening the final step to $3.84$). On $5\mathrm{k}$ paired LightningDiT-XL latents under held-out DINOv2 ViT-L/14 FD (absent from training), VA-VAE scores $29.89$, same-size pixel CNN $31.14$, and Drop-In \ours{} $31.51$. For Base 80-epoch samples, pinholes are $0.0030\%$ at $16\mathrm{k}$ ($98{,}327$ of $3.28\mathrm{B}$ pixels) and $0.0010\%$ at Tree $4\mathrm{k}$ (IS $156.9$); on VA-VAE's $10\mathrm{k}$ CFG sweep, CFG $2.0$ yields IS $326.25$ / $\fd$ $67.03$ vs.\ $209.38$ / $81.41$ at CFG $1.5$.
\emph{Controlled AFHQ/Imagenette CIs.} Across $2{\times}3$ seeds on AFHQ-256 (Table~\ref{tab:stage2_afhq}), Base's mean paired FID difference vs.\ Pixel-Gen is $+0.32$ (95\% CI $[0.01, 0.62]$; $20\mathrm{k}$ pooled $+0.22$). With the same static-weight AE, single-stage and two-stage tie ($-0.09$ mean paired, 95\% CI $[-0.32, 0.14]$; pooled $-0.17$), confirming that Base's gain over Two-Stage comes from progressive supervision.
Table~\ref{tab:heldout_ssim_vgg} adds held-out SSIM and LPIPS with two backbones on $2{,}000$ paired ImageNet-1K validation images, and Table~\ref{tab:nongen_2dgs} compares \ours{} with feed-forward 2DGS predictors that have no generative latent.

\begin{table}[!htbp]
  \centering
  \footnotesize
  \renewcommand{\arraystretch}{1.0}
  \setlength{\tabcolsep}{5.6pt}
  \caption{\textbf{Held-out SSIM and symmetric dual-backbone LPIPS on $n{=}2{,}000$ paired ImageNet-1K val images} (unified ADM center-crop preprocessing). On held-out SSIM, Base \ours{} outperforms VA-VAE, REPA-E, VAR-VAE, and SVG; LPIPS exhibits expected symmetric alignment with each tokenizer's training backbone (AlexNet for \ours{}, VGG for VA-VAE/REPA-E/GPSToken). Best per group in red.}
  \label{tab:heldout_ssim_vgg}
  \begin{tabular}{lccccc}
    \toprule
    \textbf{Tokenizer ($256^2$)} & \textbf{Train LPIPS} & \textbf{PSNR (dB)$\uparrow$} & \textbf{Held-Out SSIM$\uparrow$} & \textbf{LPIPS (Alex)$\downarrow$} & \textbf{LPIPS (VGG)$\downarrow$} \\
    \midrule
    VA-VAE (f16d32, $69.8\mathrm{M}$)~\cite{yao2025vavae} & VGG & $26.24^\dagger$ & 0.7570 & 0.0500 & 0.1122 \\
    REPA-E (E2E-VA-VAE, $69.8\mathrm{M}$)~\cite{leng2025repae} & VGG & 26.19 & 0.7484 & 0.0519 & 0.1267 \\
    VAR-VAE ($109.0\mathrm{M}$)~\cite{tian2024var} & VGG & 22.77 & 0.6388 & 0.1090 & 0.1864 \\
    SVG (DINOv3-S/16+, $83.0\mathrm{M}$)~\cite{shi2025svg} & VGG & 22.84 & 0.6247 & 0.1067 & 0.2100 \\
    GPSToken-L256 ($128.7\mathrm{M}$)~\cite{gpstoken2025} & VGG & \best{29.47} & \best{0.8260} & \best{0.0468} & \best{0.0841} \\
    \midrule
    Pixel CNN (same size as ours, VA-VAE enc.) & AlexNet & 26.27 & 0.7515 & 0.0534 & \best{0.1488} \\
    \ours{} Drop-In (VA-VAE enc., $16\mathrm{k}$ / $8\mathrm{k}$, Ours) & AlexNet & 26.10 / 26.04 & 0.7455 / 0.7422 & 0.0592 / 0.0717 & 0.1735 / 0.2441 \\
    \ours{} Base ($K{=}16\mathrm{k}$, $25.32\mathrm{M}$, Ours) & AlexNet & \best{27.29}$^\dagger$ & \best{0.7736} & \best{0.0367} & 0.1733 \\
    \bottomrule
  \end{tabular}
  \vspace{1pt}
  \begin{minipage}{\textwidth}\scriptsize
  $^\dagger$Under VA-VAE's official tensor resize on the same $2{,}000$ images, Base \ours{} reaches $28.705\,$dB vs.\ VA-VAE $27.632\,$dB ($+1.073\,$dB).
  \end{minipage}
\end{table}

\begin{table}[!htbp]
  \centering
  \footnotesize
  \renewcommand{\arraystretch}{1.0}
  \setlength{\tabcolsep}{5.0pt}
  \caption{\textbf{Comparison with non-generative feed-forward 2DGS baselines on all 50,000 ImageNet-1K validation images ($256^2$).} Unlike generative tokenizers in Table~\ref{tab:in1k_stage1}, these baselines condition directly on the input image and do not provide a sampleable latent space.}
  \label{tab:nongen_2dgs}
  \begin{tabular}{lcccccc}
    \toprule
    \textbf{Method} & \textbf{Generative Latent} & \textbf{Multi-LoD} & \textbf{Params} & \textbf{rFID$\downarrow$} & \textbf{PSNR$\uparrow$} & \textbf{LPIPS$_\text{A}\!\downarrow$} \\
    \midrule
    Fast-2DGS~\cite{wang2026fast2dgs} ($16\mathrm{k}$, no tuning) & \xmark & single & 7.5M & 27.75 & 25.23 & 0.2616 \\
    Instant-GI~\cite{zeng2025instantgi} (${\approx}7.4\mathrm{k}$, no tuning) & \xmark & single & 100.0M & 9.74 & 28.16 & 0.1229 \\
    AIR (ps=5)~\cite{zeng2026air} (${\approx}9.0\mathrm{k}$) & \xmark & multi-stage & 392.6M & 2.30 & 30.63 & 0.0565 \\
    Gaussifier$^\ddagger$~\cite{zhou2026gaussifier} (${\approx}13.1\mathrm{k}$, 7 steps) & \xmark & single & 2.8M & 0.25 & 39.44 & 0.0104 \\
    \midrule
    \ours{} Base ($K{=}16{,}384$, Ours) & \cmark{} ($16{\times}16{\times}32$) & 4-level tree & 25.32M & 1.17 & 27.27 & 0.0342 \\
    \bottomrule
  \end{tabular}
  \vspace{1pt}
  \begin{minipage}{\textwidth}\scriptsize
  $^\ddagger$Gaussifier reads ground truth in every refinement step ($49.1\,\mathrm{ms/img}$). Instant-GI ($28.16\,$dB) and AIR ($30.63\,$dB) achieve higher PSNR with fewer primitives (${\sim}7.4\mathrm{k}/9.0\mathrm{k}$) under distortion-only training; LPIPS$_\text{A}$ uses AlexNet.
  \end{minipage}
\end{table}

\section{Control after Decoding}
\label{app:control}

\subsection{Merge-Tree Cuts versus Non-Tree Dropping}
\label{app:gram_pruning}

To test whether reducing 2D primitives needs moment-conserving tree merging, Table~\ref{tab:exp33_gram} compares three zero-training schemes on the first $N{=}500$ ImageNet-1K validation images at $K \in \{8{,}192, 4{,}096, 2{,}048, 1{,}024\}$ using the standard Base \ours{} checkpoint ($200\mathrm{k}$ EMA, $\sigma_{\min}{=}0.55$, aspect ${\le}4$).
\emph{Uniform merge} cuts the tree at fixed $2{\times}2$ levels and, between levels, splits parents breadth-first (Appendix~\ref{app:protocol}). \emph{Variance pruning} expands the tree by the priority $s(p)$. \emph{Non-tree Gram drop} removes individual leaves by their $L_2$ Gram overlap $G_{ij} = \langle \phi_i, \phi_j\rangle_{L_2(\RR^2)}$, with 4-phase red--black scheduling and a soft overlap penalty ($38.22\,\mathrm{ms}$ at $B{=}1, 4\mathrm{k}$).

Non-tree dropping fails on this test. At $K{=}4\mathrm{k}/2\mathrm{k}/1\mathrm{k}$ it tears $0.71\%$, $4.72\%$, and $16.09\%$ of pixels into black pinholes ($95.6\times$ Variance pruning at $4\mathrm{k}$) and lowers GT PSNR by $4.03$, $8.81$, and $14.95\,$dB, down to $13.61\,$dB. Both merge-tree schemes keep pinholes at or below $0.0153\%$ over $K{=}4\mathrm{k}$--$1\mathrm{k}$.
The two tree schemes serve different goals. For unweighted global quality at $K{\le}4{,}096$, Uniform merge is better ($4\mathrm{k}$ $\mathrm{LPIPS}_\text{A}(\text{GT})$ $0.0553$ vs.\ $0.0846$; $\sclpips$ $0.0369$ vs.\ $0.0642$). Variance pruning gives the highest self-consistency PSNR at every budget ($8\mathrm{k}$: $37.22$ vs.\ $33.99\,$dB) and supports ROI reallocation.

\begin{table}[!htbp]
  \centering
  \scriptsize
  \renewcommand{\arraystretch}{0.88}
  \setlength{\tabcolsep}{3.2pt}
  \caption{\textbf{Zero-training merge-tree cuts vs.\ non-tree dropping on ImageNet-1K val ($N{=}500$ sequential; standard Base \ours{} $200\mathrm{k}$ EMA checkpoint).} Full $16\mathrm{k}$: $\mathrm{PSNR(GT)}{=}28.55\,$dB, $\mathrm{LPIPS}_\text{A}(\text{GT}){=}0.0337$, $\mathrm{LPIPS}_\text{V}(\text{GT}){=}0.1692$, pinholes $0.0064\%$. Uniform merge leads on unweighted $\mathrm{LPIPS}_\text{A}(\text{GT})$ and $\sclpips$ at $K{\le}4\mathrm{k}$; Variance pruning leads on $\scpsnr$ at every budget; non-tree dropping tears holes. Cut time ($B{=}1$, $K{=}4\mathrm{k}$): $38.22$ / $1.91$ / $2.17\,$ms for Gram drop / Uniform merge / Variance pruning. Best per budget in red.}
  \label{tab:exp33_gram}
  \begin{tabular}{llccccc}
    \toprule
    \textbf{Method} & \textbf{Budget $K$} & \textbf{PSNR(GT)$\uparrow$} & \textbf{LPIPS$_\text{A}$(GT)$\downarrow$} & \textbf{$\scpsnr\uparrow$} & \textbf{$\sclpips\downarrow$} & \textbf{Pinholes (\%)$\downarrow$} \\
    \midrule
    Non-tree Gram drop & $8{,}192$ & $26.80$ & $0.0935$ & $32.10$ & $0.0761$ & $0.1305\%$ \\
    Non-tree Gram drop & $4{,}096$ & $24.52$ & $0.2073$ & $26.35$ & $0.2015$ & $0.7075\%$ \\
    Non-tree Gram drop & $2{,}048$ & $19.75$ & $0.4040$ & $20.16$ & $0.4034$ & $4.7198\%$ \\
    Non-tree Gram drop & $1{,}024$ & $13.61$ & $0.5852$ & $13.70$ & $0.5856$ & $16.0922\%$ \\
    \midrule
    Uniform merge (0-param, Ours) & $8{,}192$ & \best{$28.50$} & \best{$0.0460$} & $33.99$ & $0.0260$ & \best{$0.0058\%$} \\
    Uniform merge (0-param, Ours) & $4{,}096$ & \best{$28.60$} & \best{$0.0553$} & $32.63$ & \best{$0.0369$} & \best{$0.0063\%$} \\
    Uniform merge (0-param, Ours) & $2{,}048$ & $27.02$ & \best{$0.1174$} & $28.86$ & \best{$0.1025$} & $0.0153\%$ \\
    Uniform merge (0-param, Ours) & $1{,}024$ & $26.66$ & \best{$0.1663$} & $28.14$ & \best{$0.1509$} & $0.0139\%$ \\
    \midrule
    Variance pruning (adaptive, Ours) & $8{,}192$ & $28.43$ & $0.0504$ & \best{$37.22$} & \best{$0.0241$} & $0.0069\%$ \\
    Variance pruning (adaptive, Ours) & $4{,}096$ & $28.17$ & $0.0846$ & \best{$33.00$} & $0.0642$ & $0.0074\%$ \\
    Variance pruning (adaptive, Ours) & $2{,}048$ & \best{$27.68$} & $0.1322$ & \best{$30.61$} & $0.1149$ & \best{$0.0091\%$} \\
    Variance pruning (adaptive, Ours) & $1{,}024$ & \best{$26.97$} & $0.2023$ & \best{$28.85$} & $0.1863$ & \best{$0.0105\%$} \\
    \bottomrule
  \end{tabular}
  \vspace{1pt}
  \begin{minipage}{\textwidth}\scriptsize
  $N{=}500$: the first $500$ \texttt{ILSVRC2012\_val} images in \texttt{ImageFolder} order (first $10$ classes), so full-$16\mathrm{k}$ PSNR ($28.55\,$dB) is above the 50k mean ($27.27\,$dB). LPIPS$_\text{A}$ and $\sclpips$ use AlexNet.
  \end{minipage}
\end{table}

\subhead{GPU-parallel tree cutting and descendant-aware priority $S_p$.}
Table~\ref{tab:gpu_cut_sp} evaluates GPU-parallel vectorized tree cutting and the zero-parameter descendant-aware color-variance priority $S_p$ (Appendix~\ref{app:protocol}) on the same $500$ images and standard Base checkpoint. All conservation invariants pass across every budget ($0$ budget, coverage, or heap-ID mismatches; max node error $0.0$; max moment relative error ${\le}4.32{\times}10^{-8}$). At $B{=}32$, GPU-parallel cutting reduces adaptive $8\mathrm{k}$ end-to-end latency from $3.58\,\mathrm{ms/img}$ (CPU heap) to $0.92\,\mathrm{ms/img}$ ($3.89\times$ faster; pure cut $0.058$--$0.091\,\mathrm{ms/img}$, nearly matching same-run full $16\mathrm{k}$ at $0.89\,\mathrm{ms/img}$; $K{=}4\mathrm{k}$ is $0.89\,\mathrm{ms/img}$), while $B{=}1$ drops from $8.48$ to $6.15\,\mathrm{ms}$. Replacing local $s(p)$ with $S_p$ improves every metric at $K{=}8\mathrm{k}$ and $4\mathrm{k}$ (at $8\mathrm{k}$: LPIPS$_\text{A}$ $-14.8\%$, LPIPS$_\text{V}$ $-9.9\%$), and lowers LPIPS$_\text{A}$ at $K{=}2\mathrm{k}$--$1\mathrm{k}$ (with $0.03$--$0.17\,$dB lower PSNR).

\begin{table}[!htbp]
  \centering
  \scriptsize
  \renewcommand{\arraystretch}{0.90}
  \setlength{\tabcolsep}{3.6pt}
  \caption{\textbf{GPU-parallel tree cutting and descendant-aware priority $S_p$ on standard Base \ours{} ($N{=}500$ ImageNet-1K val images).} Left: quality comparison of local $s(p)$ vs.\ descendant-aware $S_p$ across budgets. Right: end-to-end latency (decode + cut + raster) and pure cut time at $B{=}32$ and $B{=}1$ (same-run full $16\mathrm{k}$: $0.89\,\mathrm{ms/img}$ at $B{=}32$, $3.39\,\mathrm{ms}$ at $B{=}1$). Best per group in red.}
  \label{tab:gpu_cut_sp}
  \begin{minipage}[t]{0.55\textwidth}
    \centering
    \textbf{(a) Local $s(p)$ $\to$ Descendant $S_p$ quality}\\[2pt]
    \resizebox{\linewidth}{!}{%
    \begin{tabular}{lccc}
      \toprule
      \textbf{$K$} & \textbf{PSNR$\uparrow$} & \textbf{LPIPS$_\text{A}\!\downarrow$} & \textbf{LPIPS$_\text{V}\!\downarrow$} \\
      \midrule
      $8{,}192$ & $28.43{\to}\mathbf{28.49}$ & $0.0504{\to}\mathbf{0.0430}$ & $0.2436{\to}\mathbf{0.2195}$ \\
      $4{,}096$ & $28.17{\to}\mathbf{28.28}$ & $0.0846{\to}\mathbf{0.0730}$ & $0.3237{\to}\mathbf{0.3086}$ \\
      $2{,}048$ & $\mathbf{27.68}{\to}27.65$ & $0.1322{\to}\mathbf{0.1193}$ & $0.3784{\to}\mathbf{0.3736}$ \\
      $1{,}024$ & $\mathbf{26.97}{\to}26.80$ & $0.2023{\to}\mathbf{0.1799}$ & $\mathbf{0.4208}{\to}0.4248$ \\
      \bottomrule
    \end{tabular}}
  \end{minipage}\hfill
  \begin{minipage}[t]{0.43\textwidth}
    \centering
    \textbf{(b) Adaptive cut latency (ms/img, 5-rep.\ med.)}\\[2pt]
    \resizebox{\linewidth}{!}{%
    \begin{tabular}{lccc}
      \toprule
      \textbf{Config ($K$)} & \textbf{$B{=}32$ Total} & \textbf{$B{=}32$ Cut} & \textbf{$B{=}1$ Total} \\
      \midrule
      CPU heap, $s(p)$ ($8\mathrm{k}$) & $3.58$ & $2.78$ & $8.48$ \\
      GPU cut, $s(p)$ ($8\mathrm{k}$, Ours) & \best{$0.92$} & \best{$0.058$}--$0.089$ & \best{$6.15$} \\
      GPU cut, $S_p$ ($8\mathrm{k}$, Ours) & \best{$0.92$} & $0.060$--$0.091$ & $6.22$ \\
      CPU heap, $s(p)$ ($4\mathrm{k}$) & $2.34$ & $1.51$ & $6.54$ \\
      GPU cut, $s(p)/S_p$ ($4\mathrm{k}$, Ours) & \best{$0.89$} & \best{$0.037$}--$0.069$ & $\mathbf{5.40} / 5.48$ \\
      \bottomrule
    \end{tabular}}
  \end{minipage}
  \vspace{4pt}
  \begin{minipage}{\textwidth}\scriptsize
  Same $500$ images as Table~\ref{tab:exp33_gram}. $B{=}32$ Cut ranges from a prebuilt pyramid to cutting from leaves (pyramid build included); the CPU-heap Cut uses a prebuilt pyramid.
  \end{minipage}
\end{table}

\subsection{Adaptive and ROI-Weighted Cuts}
\label{app:roi}

Table~\ref{tab:roi_imagenet_full} extends Table~\ref{tab:roi_realloc} with ROI VGG LPIPS, full-image AlexNet LPIPS, re-cut time, and the drop-in decoder on the same $1{,}000$ ImageNet-1K images. Re-cut time covers the weighted cut and the render at batch size $16$. Inside the ROI, the foveated VA-VAE crop keeps the lower VGG LPIPS; over the full image, both \ours{} decoders beat it at every budget. With the ROI moved off center to $[48,144){\times}[96,192)$, the result is the same: Base \ours{} seams stay at $0.75$--$0.82$ against $1.22$--$2.52$ for the foveated crop. A uniform VA-VAE thumbnail with the same floats ($55^2$/$78^2$/$111^2$, bicubic upsampling) has lower full-image VGG LPIPS than the uniform tree at $2\mathrm{k}$ and $4\mathrm{k}$ and ties at $1\mathrm{k}$; the tree leads in full-image PSNR by $0.6$--$1.5\,$dB and in AlexNet LPIPS at every budget.

\begin{table}[!htbp]
  \centering
  \footnotesize
  \renewcommand{\arraystretch}{0.96}
  \setlength{\tabcolsep}{4.0pt}
  \caption{\textbf{ROI reallocation on ImageNet-1K against a foveated pixel crop at the same float budget} ($n{=}1{,}000$ validation images, central $96^2$ ROI, zero retraining). All adaptive/ROI cuts use local $s(p)$. Subscripts A and V mark AlexNet and VGG LPIPS. Ground-truth seam ratio is $1.00$. Re-cut ms: $B{=}16$ CPU-heap weighted cut plus render. Best per budget in red.}
  \label{tab:roi_imagenet_full}
  \resizebox{\textwidth}{!}{%
  \begin{tabular}{llcccccccc}
    \toprule
    & & \multicolumn{3}{c}{\textbf{ROI}} & \multicolumn{3}{c}{\textbf{Full image}} & & \\
    \cmidrule(lr){3-5}\cmidrule(lr){6-8}
    \textbf{$K$} & \textbf{Method} & PSNR$\uparrow$ & LPIPS$_\text{A}\!\downarrow$ & LPIPS$_\text{V}\!\downarrow$ & PSNR$\uparrow$ & LPIPS$_\text{A}\!\downarrow$ & LPIPS$_\text{V}\!\downarrow$ & Seam$\,{\to}1$ & Re-cut ms \\
    \midrule
    \multirow{5}{*}{$1{,}024$}
    & VA-VAE uniform thumbnail ($55^2$) & 22.96 & 0.4999 & 0.4193 & 23.59 & 0.5012 & \best{0.4140} & \best{0.97} & --- \\
    & VA-VAE foveated pixel ($48^2{+}27^2$) & \best{25.70} & 0.1759 & \best{0.1998} & 21.78 & 0.5748 & 0.5174 & 2.35 & --- \\
    & Base \ours{}, uniform tree (Ours) & 24.10 & 0.1724 & 0.4170 & \best{24.84} & \best{0.1832} & 0.4166 & 1.07 & --- \\
    & Drop-In \ours{}, ROI $100\times$ (Ours) & 24.70 & 0.0760 & 0.2779 & 22.59 & 0.3748 & 0.5013 & 0.84 & --- \\
    & Base \ours{}, ROI $100\times$ (Ours) & 25.64 & \best{0.0597} & 0.2768 & 22.83 & 0.3679 & 0.4982 & 0.80 & 0.41 \\
    \midrule
    \multirow{5}{*}{$2{,}048$}
    & VA-VAE uniform thumbnail ($78^2$) & 24.09 & 0.3840 & 0.3376 & 24.75 & 0.3932 & \best{0.3364} & 1.10 & --- \\
    & VA-VAE foveated pixel ($68^2{+}38^2$) & 25.85 & 0.1647 & \best{0.1834} & 22.86 & 0.5154 & 0.4529 & 2.13 & --- \\
    & Base \ours{}, uniform tree (Ours) & 24.54 & 0.1197 & 0.3851 & \best{25.33} & \best{0.1295} & 0.3889 & \best{1.02} & --- \\
    & Drop-In \ours{}, ROI $100\times$ (Ours) & 24.99 & 0.0540 & 0.1934 & 23.84 & 0.2879 & 0.4444 & 0.79 & --- \\
    & Base \ours{}, ROI $100\times$ (Ours) & \best{26.11} & \best{0.0353} & 0.1958 & 24.27 & 0.2865 & 0.4438 & 0.76 & 0.75 \\
    \midrule
    \multirow{5}{*}{$4{,}096$}
    & VA-VAE uniform thumbnail ($111^2$) & 25.03 & 0.2792 & 0.2631 & 25.74 & 0.2970 & \best{0.2643} & \best{1.05} & --- \\
    & VA-VAE foveated pixel ($96^2{+}55^2$) & 25.61 & 0.0399 & \best{0.1057} & 23.94 & 0.4277 & 0.3773 & 1.21 & --- \\
    & Base \ours{}, uniform tree (Ours) & \best{26.49} & 0.0538 & 0.2872 & \best{27.21} & \best{0.0589} & 0.2984 & 0.93 & --- \\
    & Drop-In \ours{}, ROI $100\times$ (Ours) & 25.18 & 0.0495 & 0.1673 & 25.38 & 0.1247 & 0.3431 & 0.83 & --- \\
    & Base \ours{}, ROI $100\times$ (Ours) & 26.45 & \best{0.0305} & 0.1698 & 26.34 & 0.1129 & 0.3366 & 0.84 & 1.41 \\
    \bottomrule
  \end{tabular}}
\end{table}

Two further controls separate decoder mismatch from boundary blending on the same $1{,}000$ images: foveated crops built from the same decoder (Base $16\mathrm{k}$ raster) and from the same encoder (same-size pixel CNN), each pasted with $0$, $4$, or $8\,$px linear inward feathering. Hard pasting ($0\,$px) leaves sharp border jumps (Seam $1.24$--$2.39$). Feathering over-smooths the boundary (Seam $0.40$--$0.51$) and lowers ROI PSNR by up to $1.3\,$dB. At $K{=}2\mathrm{k}$ and $4\mathrm{k}$, Base \ours{} ROI beats the same-decoder feathered crops on every full-image metric and on Seam; Fig.~\ref{fig:roi_visual} shows the boundaries.

\subsection{Analytic Affine Transforms}
\label{app:anyres}

In Eq.~\eqref{eq:affine_equiv}, the Triton rasterizer evaluates integer pixel coordinates $\mathbf{p} \in \{0,\dots,W{-}1\} \times \{0,\dots,H{-}1\}$, while the $128{\times}128$ leaf anchors sit at cell centers $\mathbf{u}_i = ((c{+}0.5)\Delta, (r{+}0.5)\Delta)$ with $\Delta{=}2$. Under scale $s = H'/H$, the linear map $(\boldsymbol{\mu}_i', \boldsymbol{\Sigma}_i') = (s\boldsymbol{\mu}_i, s^2\boldsymbol{\Sigma}_i)$ differs from the half-pixel-aligned map $s(\mathbf{p}{+}0.5){-}0.5$ by a constant shift of $(s{-}1)/2$ output pixels per axis. Tables~\ref{tab:affine_single} and~\ref{tab:affine_imagenet} use the half-pixel-aligned map: same-size edits act about the pixel-index center $(W{-}1)/2$, and the $2{\times}$ render maps $\mathbf{p}$ to $2\mathbf{p}{+}0.5$.
Table~\ref{tab:affine_imagenet} quantifies repeated round trips and $2{\times}$ rendering to $512^2$ on ImageNet-1K with Base \ours{} and VA-VAE. Round trips apply the transform and its inverse and compare the $[40,216)^2$ interior with step zero; pixel paths keep a $48$-pixel margin. The affine rows use the first $500$ of $1{,}000$ class-stratified validation images (one per class); the $512^2$ test uses the $500$ images of Table~\ref{tab:affine_single}, whose shorter side is at least $512$.

Table~\ref{tab:affine_single} gives each path a ground truth for the edited image. We take the first $500$ ImageNet-1K validation images whose shorter side is at least $512$, form the ADM $512^2$ crop, and feed every model its $2{\times}2$ box downsample. The target applies the same edit to the $512^2$ crop with Lanczos-3 and then box-downsamples it, so it does not depend on any $256^2$ resampler. All paths are scored on the $[40,216)^2$ interior.

\begin{table}[!htbp]
  \centering
  \footnotesize
  \renewcommand{\arraystretch}{0.90}
  \setlength{\tabcolsep}{4.0pt}
  \caption{\textbf{One analytic edit is as faithful as one resampling of the same render.} $500$ ImageNet-1K validation images; ground truth edited at $512^2$ and downsampled. Base \ours{}, analytic minus raster + Lanczos-3: $-0.06\,$dB PSNR (95\% bootstrap CI $[-0.063, -0.054]$) at $17.3^\circ$/$1.23\times$. The last row resamples the real $256^2$ input and shows that one resampling costs little next to decoder error. The $30^\circ$ rotation and $1.5\times$ zoom give the same PSNR ranking, with analytic edits within $0.07\,$dB of raster + Lanczos-3. Best decoder path in red.}
  \label{tab:affine_single}
  \begin{tabular}{lccc}
    \toprule
    & \multicolumn{3}{c}{\textbf{$17.3^\circ$, $1.23\times$}} \\
    \cmidrule(lr){2-4}
    \textbf{Path} & PSNR$\uparrow$ & LPIPS$_\text{A}\!\downarrow$ & LPIPS$_\text{V}\!\downarrow$ \\
    \midrule
    VA-VAE + Lanczos-3 & 25.39 & 0.0700 & \best{0.1691} \\
    \ours{} Drop-In raster + Lanczos-3 & 25.19 & 0.0889 & 0.2329 \\
    \ours{} Base raster + Lanczos-3 & \best{26.31} & 0.0742 & 0.2360 \\
    \ours{} Drop-In, analytic (Ours) & 25.14 & 0.0824 & 0.2401 \\
    \ours{} Base, analytic (Ours) & 26.25 & \best{0.0666} & 0.2421 \\
    \midrule
    Real $256^2$ input + Lanczos-3 & 36.62 & 0.0153 & 0.0362 \\
    \bottomrule
  \end{tabular}
\end{table}

\begin{table}[!htbp]
  \centering
  \footnotesize
  \renewcommand{\arraystretch}{0.90}
  \setlength{\tabcolsep}{4.6pt}
  \caption{\textbf{Affine edits and $2{\times}$ re-rasterization on ImageNet-1K} ($17.3^\circ$ rotation, $1.23\times$ scale, shift $(+1.37,-0.63)$ px; $n{=}500$). Parameter-space composition is exact by construction, so its round trips return to step zero. At $512^2$, Base parameter space minus raster + Lanczos-3 is $-0.02\,$dB PSNR (95\% bootstrap CI $[-0.030, -0.018]$); with the same VA-VAE encoder, Drop-In parameter space minus same-size pixel CNN + Lanczos-3 is $-0.21\,$dB ($[-0.22, -0.20]$). Best in red.}
  \label{tab:affine_imagenet}
  \begin{tabular}{lcccccc}
    \toprule
    & \multicolumn{3}{c}{\textbf{Round-trip PSNR (dB)}} & \multicolumn{3}{c}{\textbf{$2{\times}$ to $512^2$ vs.\ real $512^2$}} \\
    \cmidrule(lr){2-4}\cmidrule(lr){5-7}
    \textbf{Path} & $1\times$ & $3\times$ & $5\times$ & PSNR$\uparrow$ & LPIPS$_\text{A}\!\downarrow$ & LPIPS$_\text{V}\!\downarrow$ \\
    \midrule
    VA-VAE + Lanczos-3 & 48.15 & 40.91 & 38.10 & 25.16 & \best{0.2092} & \best{0.2842} \\
    Pixel CNN (same size as ours) + Lanczos-3 & --- & --- & --- & 25.14 & 0.2427 & 0.3233 \\
    \ours{} Base raster + Lanczos-3 & 51.31 & 43.71 & 40.64 & \best{25.88} & 0.2595 & 0.3454 \\
    \ours{} Drop-In, parameter space (Ours) & --- & --- & --- & 24.93 & 0.2251 & 0.3721 \\
    \ours{} Base, parameter space (Ours) & \textbf{$\infty$} & \textbf{$\infty$} & \textbf{$\infty$} & 25.86 & 0.2244 & 0.3658 \\
    \bottomrule
  \end{tabular}
\end{table}

\section{Ablation Supplement}
\label{app:nesting_lod}

\begin{figure}[!htbp]
  \centering
  \setlength{\apw}{0.90\textwidth}
  \makebox[\apw]{\makebox[\dimexpr\apw/9\relax]{}\makebox[\dimexpr2\apw/9\relax][c]{\footnotesize\textbf{$K{=}16{,}384$}}\makebox[\dimexpr2\apw/9\relax][c]{\footnotesize\textbf{$K{=}4{,}096$}}\makebox[\dimexpr2\apw/9\relax][c]{\footnotesize\textbf{$K{=}1{,}024$}}\makebox[\dimexpr2\apw/9\relax][c]{\footnotesize\textbf{$K{=}256$}}}\\[1pt]
  \makebox[\apw]{\apcol{9}{Ground truth}\apcol{9}{Leaf-only}\apcol{9}{4-level}\apcol{9}{Leaf-only}\apcol{9}{4-level}\apcol{9}{Leaf-only}\apcol{9}{4-level}\apcol{9}{Leaf-only}\apcol{9}{4-level}}\\[1pt]
  \includegraphics[width=\apw]{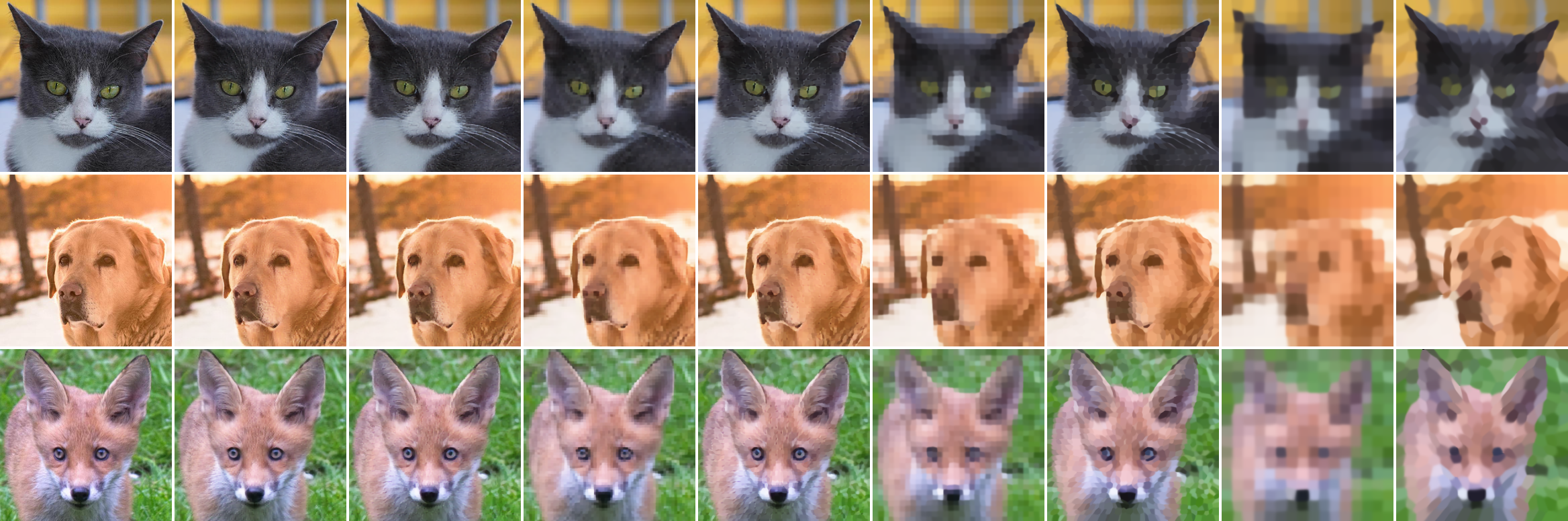}
  \vspace{-4pt}
  \caption{\textbf{Without multi-level supervision, coarse cuts collapse into blocks.} AFHQ-256 validation reconstructions at matched Gaussian counts. Leaf-only and 4-level static-weight \ours{} look alike at $16\mathrm{k}$. At $4\mathrm{k}$ the leaf-only tree already softens, and at $1\mathrm{k}$ and $256$ it turns into square blocks. Table~\ref{tab:nesting_tax} gives the metrics.}
  \label{fig:nesting_tax}
\end{figure}

Table~\ref{tab:nesting_tax} and Figure~\ref{fig:nesting_tax} test whether the merge tree needs supervision at every level. They compare leaf-only \ours{}, trained on the $16\mathrm{k}$ leaves only, with 4-level static-weight \ours{}. Leaf-only \ours{} matches Pixel-AE at $K{=}16{,}384$, but its coarse cuts degrade: $\sclpips$ at $K{=}4\mathrm{k}$ is $10.1\times$ worse, and at $K{\le}1{,}024$ the cuts turn into square blocks.

\begin{table}[!htbp]
  \centering
  \scriptsize
  \renewcommand{\arraystretch}{0.90}
  \setlength{\tabcolsep}{5.2pt}
  \caption{\textbf{Multi-level supervision ablation on AFHQ-256 (leaf-only, 4-level static-weight, and progressive Base \ours{}).} Without multi-level supervision, coarse cuts degrade at $K{=}4\mathrm{k}$ ($10.1\times$ worse $\sclpips$) and collapse into blocks at $K{\le}1\mathrm{k}$; progressive supervision (Base) balances full-leaf fidelity and coarse-cut coherence across budgets. Best per budget in red.}
  \label{tab:nesting_tax}
  \begin{tabular}{l|cc|cc}
    \toprule
    \multirow{2}{*}{\textbf{Supervision / LoD Budget}} & \multicolumn{2}{c|}{\textbf{Stage-1 Val Recon ($N{=}1{,}446$)}} & \multicolumn{2}{c}{\textbf{Stage-2 Gen 5k Pooled vs.\ AFHQ train}} \\
    & $\rfid\!\downarrow$ & LPIPS$_\text{A}\!\downarrow$ & FID$\downarrow$ & $\sclpips\!\downarrow$ \\
    \midrule
    \multicolumn{5}{l}{\textit{Leaf-only \ours{} (resumed, $\sigma_{\min}{=}0.70$, supervised only at $16\mathrm{k}$)}} \\
    $K{=}16{,}384$ (leaf) & \best{5.05} & \best{0.0338} & \best{8.58} & 0.0000 \\
    $K{=}4{,}096$ & 28.48 & 0.2396 & 28.34 & 0.2267 \\
    $K{=}1{,}024$ & 138.44 & 0.4773 & 140.49 & 0.4665 \\
    $K{=}256$ & 285.71 & 0.6427 & 271.80 & 0.6297 \\
    \midrule
    \multicolumn{5}{l}{\textit{4-level static-weight \ours{} (resumed, $\sigma_{\min}{=}0.70$; Table~\ref{tab:pinhole_ablation}(f))}} \\
    $K{=}16{,}384$ (leaf) & 7.02 & 0.0398 & 10.70 & 0.0000 \\
    $K{=}4{,}096$ & \best{17.84} & \best{0.0497} & \best{20.02} & \best{0.0224} \\
    $K{=}1{,}024$ & 68.92 & \best{0.1473} & 69.65 & \best{0.1280} \\
    $K{=}256$ & \best{196.14} & \best{0.4082} & \best{190.26} & \best{0.3889} \\
    \midrule
    \multicolumn{5}{l}{\textit{Base \ours{} (Ours; progressive supervision, from scratch, $\sigma_{\min}{=}0.55$; Table~\ref{tab:stage2_afhq})}} \\
    $K{=}16{,}384$ (leaf) & 5.92 & 0.0366 & 9.95 & 0.0000 \\
    $K{=}4{,}096$ & 20.24 & 0.0538 & 21.86 & 0.0310 \\
    $K{=}1{,}024$ & \best{64.50} & 0.1806 & \best{64.56} & 0.1630 \\
    $K{=}256$ & 202.58 & 0.4442 & 195.70 & 0.4265 \\
    \bottomrule
  \end{tabular}\\[2pt]
  \begin{minipage}{0.96\textwidth}\scriptsize
  All models use the same $1{,}446$ val images and $5\mathrm{k}$ pooled CFG $1.5$ draws (seeds $0/1/2$); LPIPS$_\text{A}$ and $\sclpips$ use AlexNet. Under matched from-scratch $\sigma_{\min}{=}0.55$ training (Table~\ref{tab:pinhole_ablation}(b)), Base beats static-weight on $4\mathrm{k}$ rFID ($20.24/18.47$ vs.\ $21.15$) with a slight coarse LPIPS trade-off ($0.0538/0.0557$ vs.\ $0.0496$); $17.84$ above comes from the resumed $\sigma_{\min}{=}0.70$ run.
  \end{minipage}
\end{table}

\FloatBarrier
\section{Qualitative Gallery}
\label{app:internals}

\begin{figure}[!htbp]
  \centering
  \includegraphics[width=0.82\textwidth]{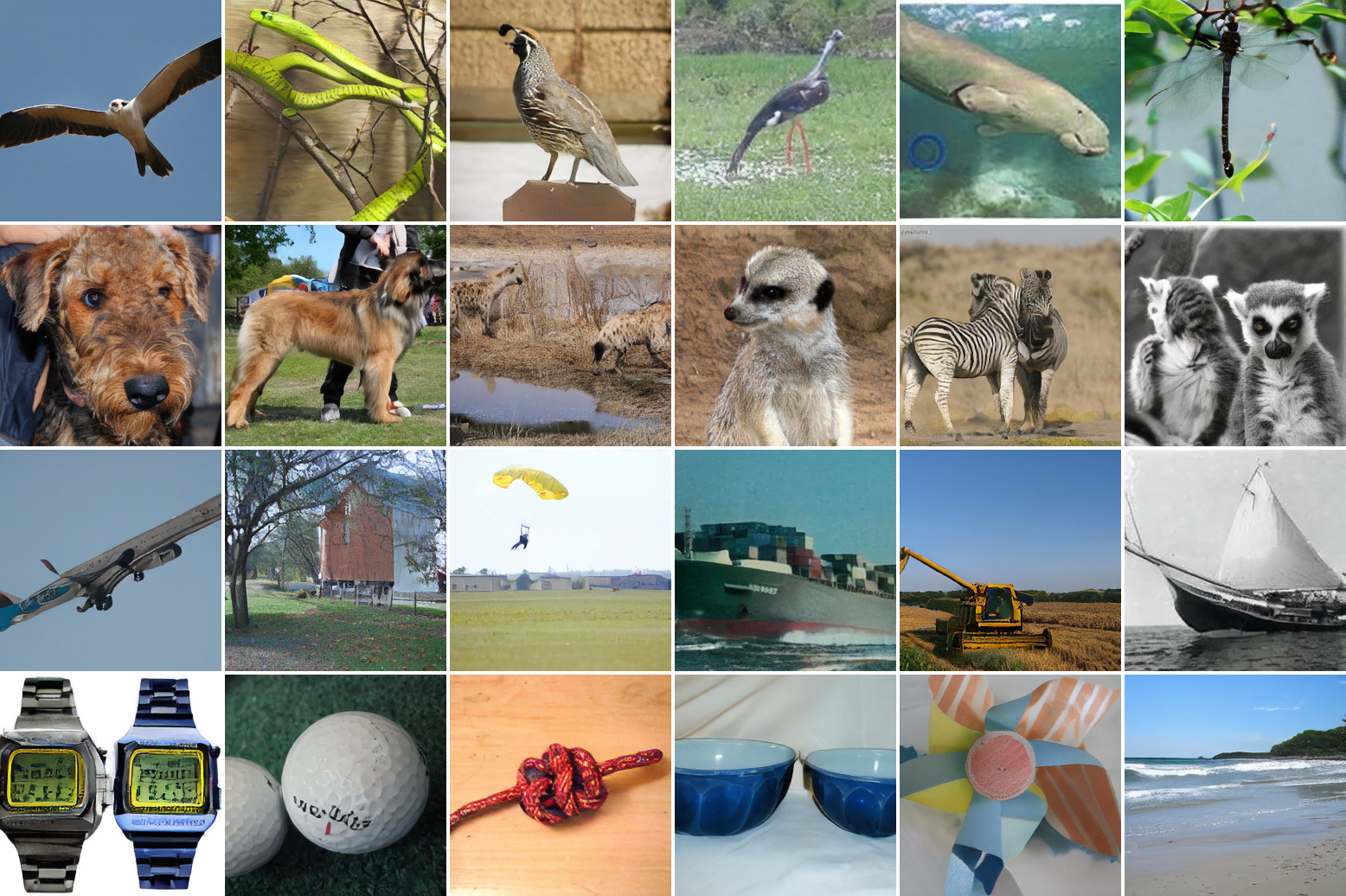}
  \vspace{-4pt}
  \caption{\textbf{ImageNet-1K $256^2$ samples decoded in one pass by the $10.14\mathrm{M}$ \ours{} drop-in at $16\mathrm{k}$.} Uncropped; frozen LightningDiT-XL latents of Table~\ref{tab:stage2_in1k}, 24 classes.}
  \label{fig:gen_gallery_in1k}
\end{figure}

Figure~\ref{fig:gen_gallery_in1k} shows representative ImageNet-1K $16\mathrm{k}$ generation samples decoded in a single pass.

\FloatBarrier

\section{Capability Positioning}
\label{app:positioning}
Table~\ref{tab:positioning} expands the related-work discussion. It is a qualitative summary; quantitative comparisons are in Table~\ref{tab:in1k_stage1}.

\begin{table}[!htbp]
  \centering
  \footnotesize
  \renewcommand{\arraystretch}{0.98}
  \setlength{\tabcolsep}{3.8pt}
  \caption{\textbf{Capability comparison with representative 2024--2026 explicit 2DGS, Gaussian tokenizer, and progressive generative frameworks.} \cmark: natively supported; \tmark: partial, or targeted by design but not reported in the cited version; \xmark: unsupported. Marks summarize the cited papers; \ours{} marks refer to the evidence in this paper.}
  \label{tab:positioning}
  \begin{tabular}{lccccc}
    \toprule
    \textbf{Method} & \makecell{\textbf{Direct Explicit RGB}\\\textbf{2DGS (No Pixel Dec.)}} & \makecell{\textbf{Native Progressive /}\\\textbf{Multi-LoD}} & \makecell{\textbf{Spatially Adaptive /}\\\textbf{Local ROI}} & \makecell{\textbf{Analytic Affine \&}\\\textbf{Any-Resolution}} & \makecell{\textbf{From-Noise}\\\textbf{Synthesis}} \\
    \midrule
    GaussianImage~\cite{zhang2024gaussianimage} & \cmark & \xmark & \tmark & \tmark & \xmark \\
    Image-GS~\cite{zhang2025imagegs} & \cmark & \cmark & \cmark & \tmark & \xmark \\
    Instant-GI~\cite{zeng2025instantgi} & \cmark & \xmark & \cmark & \tmark & \xmark \\
    Fast-2DGS~\cite{wang2026fast2dgs} & \cmark & \xmark & \tmark & \tmark & \xmark \\
    AIR~\cite{zeng2026air} & \cmark & \cmark & \cmark & \tmark & \xmark \\
    Gaussifier~\cite{zhou2026gaussifier} & \cmark & \xmark & \cmark & \tmark & \xmark \\
    P-GSVC~\cite{pgsvc2026} & \cmark & \cmark & \tmark & \cmark & \xmark \\
    \midrule
    GaussianToken~\cite{gaussiantoken2025} & \xmark & \xmark & \tmark & \xmark & \tmark \\
    VGQ~\cite{vgq2025} & \xmark & \xmark & \xmark & \xmark & \tmark \\
    GPSToken~\cite{gpstoken2025} & \xmark & \xmark & \cmark & \xmark & \cmark \\
    LoT Diffusion~\cite{lotdiffusion2026} & \xmark & \tmark & \cmark & \xmark & \cmark \\
    VAR~\cite{tian2024var}, FlexTok~\cite{bachmann2025flextok} & \xmark & \cmark & \xmark & \xmark & \cmark \\
    InfGen~\cite{han2025infgen}, LIIF-LDM~\cite{kim2024arbscale} & \xmark & \xmark & \xmark & \tmark & \cmark \\
    ARGS~\cite{ruan2026args} (3DGS) & \xmark & \cmark & \tmark & \tmark & \cmark \\
    \midrule
    \textbf{\ours{} (Ours)} & \textbf{\cmark} & \textbf{\cmark} & \textbf{\tmark}$^\ddagger$ & \textbf{\cmark} & \textbf{\cmark} \\
    \bottomrule
  \end{tabular}
  \vspace{1.5pt}
  \begin{minipage}{\textwidth}\scriptsize
  $^\ddagger$Full-$16\mathrm{k}$ leaf centers stay within $\pm 3\,$px of a regular $128^2$ lattice; spatial adaptivity and user-ROI reallocation come post-hoc and training-free from merge-tree pruning (Appendix~\ref{app:roi}).
  Explicit 2DGS representations inherently support analytic affine and any-resolution rendering; \tmark{} marks cited papers that do not report that evaluation. InfGen and LIIF-LDM support arbitrary-scale and affine coordinate queries via continuous/coordinate decoders, but each transform requires a per-pixel neural forward pass (\tmark). GaussianToken and VGQ report reconstruction only (\tmark); LoT Diffusion varies token density within one sample rather than emitting a LoD stack; ARGS predicts 3DGS object trees, not 2D images.
  \end{minipage}
\end{table}

\end{document}